\documentclass[11pt]{article}
\usepackage[margin=1in]{geometry}
\usepackage{amsmath,amssymb,amsthm}
\usepackage[round]{natbib}
\usepackage{graphicx}
\usepackage{tikz}
\newtheorem{theorem}{Theorem}
\newtheorem{proposition}[theorem]{Proposition}
\newtheorem{lemma}[theorem]{Lemma}
\newtheorem{corollary}[theorem]{Corollary}
\theoremstyle{definition}
\newtheorem{definition}[theorem]{Definition}

\newcommand{\be}{\begin{equation}}
\newcommand{\ee}{\end{equation}}

\usepackage{physics}

\usepackage[utf8]{inputenc} % allow utf-8 input
\usepackage[T1]{fontenc}    % use 8-bit T1 fonts
\usepackage{hyperref}       % hyperlinks
\usepackage{url}            % simple URL typesetting
\usepackage{booktabs}       % professional-quality tables
\usepackage{nicefrac}       % compact symbols for 1/2, etc.
\usepackage{microtype}      % microtypography
\usepackage{xcolor}         % colors

\usepackage{pgfplots}
\pgfplotsset{compat=1.18}
\usepackage{xcolor}

\usepackage[capitalize,noabbrev]{cleveref}
\crefname{theorem}{Theorem}{Theorems}
\crefname{proposition}{Proposition}{Propositions}
\crefname{lemma}{Lemma}{Lemmas}
\crefname{corollary}{Corollary}{Corollaries}
\crefname{definition}{Definition}{Definitions}
\crefname{remark}{Remark}{Remarks}
\crefname{assumption}{Assumption}{Assumptions}
\crefname{equation}{Equation}{Equations}
\crefname{algocf}{Algorithm}{Algorithms} 
\usepackage{comment}
\usepackage{times}
\usepackage{booktabs}
\usepackage{enumerate}
\usepackage[utf8]{inputenc} % allow utf-8 input
\usepackage[T1]{fontenc}    % use 8-bit T1 fonts
\usepackage{hyperref}       % hyperlinks
\usepackage{url}            % simple URL typesetting
\usepackage{amsfonts}       % blackboard math symbols
\usepackage{nicefrac}       % compact symbols for 1/2, etc.
\usepackage{microtype}      % microtypography
\usepackage{placeins}
\makeatletter
\newsavebox{\@brx}
\newcommand{\llangle}[1][]{\savebox{\@brx}{\(\m@th{#1\langle}\)}%
  \mathopen{\copy\@brx\kern-0.5\wd\@brx\usebox{\@brx}}}
\newcommand{\rrangle}[1][]{\savebox{\@brx}{\(\m@th{#1\rangle}\)}%
  \mathclose{\copy\@brx\kern-0.5\wd\@brx\usebox{\@brx}}}
\makeatother

\newcommand{\beq}{\begin{equation}}
\newcommand{\eeq}{\end{equation}}
\newcommand{\bal}{\begin{align}}
\newcommand{\eal}{\end{align}}
\newcommand{\bals}{\begin{align*}}
\newcommand{\eals}{\end{align*}}
\newcommand{\barr}[1]{\begin{array}{#1}}
\newcommand{\earr}{\end{array}}

\newcommand{\bth}{\begin{theorem}}
\newcommand{\bl}{\begin{lemma}}
\newcommand{\el}{\end{lemma}}
\newcommand{\bp}{\begin{proposition}}
\newcommand{\ep}{\end{proposition}}
\newcommand{\bdf}{\begin{definition}}
\newcommand{\edf}{\end{definition}}
\newcommand{\bcor}{\begin{corollary}}
\newcommand{\eps}{\varepsilon}

\newcommand{\RR}{{\bf R}}

\newcommand{\xx}{{\bf x}}
\newcommand{\XX}{{\bf X}}
\newcommand{\ww}{{\bf w}}

\def\E{\mathbb{E}}
\def\var{\hbox{\rm Var}}
\def\eps{\varepsilon}

\def\fp2u{\frac{\partial^2}{\partial u^2}}

\def\parsec{\par\noindent}

\def\med{\medskip\parsec}

\def\bI{{\bf I}}

\def\bu{{\bf u}}

\def\bX{{\bf X}}

\def\bu{{\bf u}}

\def\bI{{\bf I}}

\def\bx{{\bf x}}
\def\x{\mathbf{x}}

\def\bw{{\bf w}}
\def\bp{{\bf p}}

\def\la{\langle}
\def\ra{\rangle}

\def\bth{{\boldsymbol\theta}}

\def\S{{\cal S}}

\renewcommand{\S}{\mathcal{S}}

\def\CH{{\cal H}}

\def\bB{{\bf B}}

\def\bz{{\bf z}}
\def\bu{{\bf u}}

\def\det{{\rm det}}
\def\ba{{\bf a}}
\def\bw{{\bf w}}
\def\bx{{\bf x}}

\def\be{{\bf e}}

\def\bI{{\bf I}}

\global\long\def\RR{\mathbb{R}}

\newcommand{\bfx}{\mathbf{x}}

\def\xw{{\langle \bw |\bx \rangle}}

\def\bbB{\bar{\bB}}

\def\mR{\mathbb{R}}
\def\oB{\bar{\bB}}%{\overline{\bB}}

\title{Sharp Minimax Regret for General Classes with Unbounded Weights}
\usepackage{times}
\author{Michael Drmota\thanks{TU Wien, Austria. Email: \texttt{michael.drmota@tuwien.ac.at}}
\and Philippe Jacquet\thanks{INRIA, France. Email: \texttt{philippe.jacquet@inria.fr}}
\and Wojciech Szpankowski\thanks{Purdue University, USA. Email: \texttt{szpan@purdue.edu}}}
\date{}

\hypersetup{colorlinks=true,linkcolor=blue,citecolor=blue,urlcolor=blue}
\begin{document}

\maketitle

\begin{abstract}
In online learning, a learner sequentially predicts labels over $T$
rounds, incurring loss at each step. 
The \emph{regret} measures the learner's total loss over $T$ rounds relative to the best expert from a given class. In this paper, we study the \emph{minimax regret} with logarithmic loss for a \textit{general class} of experts including probit function, under mild regularity conditions, but with \textit{unbounded} $d$-dimensional weights, a regime that has received comparatively little attention in the literature. The minimax regret with logarithmic loss is fully characterized by the \emph{Shtarkov sum}, a fundamental complexity measure that we analyze precisely using tools from analytic combinatorics.
Our main results provide a \emph{sharp} characterization of the average Shtarkov sum and, consequently, of the average minimax regret with unbounded weights, up to second-order asymptotics. For weights bounded by $R \le T/(\log T)^{4.5}$ the average minimax regret grows as
$
\frac{d}{2}\log T \;+\; \frac{d-2}{2}\log R \;+\; O(\log \log T). 
$
In particular, for $R = T^{\alpha}$ the leading term scales linearly with $\alpha$: the regret grows as $\left[\tfrac{d}{2}(1 + \alpha)-\alpha\right]\log T$ for $\alpha \leq 1$, and undergoes a \emph{phase transition} at $\alpha = 1$, beyond which the regret approaches $d\log T$, independent of $\alpha$. This solves the open problem of \cite{djws24a} who derived the regret only for logistic regression and $\alpha\le 1/4$.
\end{abstract}

\section{Introduction}

Sequential prediction under logarithmic loss lies at the junction of online
learning and universal coding: the minimax regret against a class of experts
equals the logarithm of the Shtarkov sum \citep{shtarkov1987}, and for smooth
$d$-parameter classes over a bounded parameter set it grows as
$\frac{d}{2}\log\frac{T}{2\pi} + \log\int\sqrt{\det I(w)}\,dw + o(1)$
\citep{rissanen1996,clarke1990} (see also \citep{js04}). This classical picture breaks down when the
parameters are unbounded. For generalized linear experts $p(\langle w,x\rangle)$
with $\|w\|\le R$, the Fisher-information integral diverges as $R\to\infty$
(for $d\ge 2$). The regret is then known to move from $\frac{d}{2}\log T$ for
bounded weights to $d\log T$ for $R=\infty$ \citep{djws26}, yet how it
moves between the two regimes, that is, its second-order dependence on $R$,
has so far been characterized only for logistic regression with
$R=O(T^{1/4})$ \citep{djws24a}. In this paper, we describe the transition
for all $R=O(T/(\log T)^{4.5})$ and for a broad class of experts,
including Gaussian-type tails such as probit, whose analysis
differs substantially from the logistic case. We show that the expected
fixed-design regret equals
$\frac{d}{2}\log T + \frac{d-2}{2}\log R + O(\log\log T)$. Hence for
$R=T^{\alpha}$ the growth rate $\frac{d}{2}(1+\alpha)-\alpha$ increases
linearly in $\alpha$ over the whole range $0<\alpha<1$
 which solves the open problem of \cite{djws24a}.

% The problem of online learning under logarithmic loss and its regret analysis has been intensively studied over the last decade \cite{grunwald07,rakhlin2015sequential,foster18,wu2022precise,whgs23,wgs26}. Yet precise second-order asymptotics for unbounded weights and general expert classes remain largely absent from the literature, with the notable exceptions of \cite{djws24a} and \cite{djws26} for logistic regression
% (see also \cite{rakhlin2024}). In this paper, we fill this gap by proving several conjectures from \cite{djws24a} and extending those results to more general hypothesis classes.

To set the stage for our discussion, we recall that the online learning problem can be described as a game between nature/environment and a learner/predictor. Broadly, the objective of the learner is to process past observations to predict the next realization of nature's labeling sequence. At each round $t \in \mathbb{N}$, the learner receives a $d$-dimensional data/feature vector $\mathbf{x}_t \in \mathbb{R}^d$ to make a prediction $\hat{y}_t \in [0,1]$ of the true label $y_t \in \{-1,1\}$. 
Once a prediction is made, nature reveals the true label $y_t$, and the learner incurs some \textit{loss} evaluated based on a predefined function $\ell: \hat{\mathcal{Y}} \times \mathcal{Y} \rightarrow \mathbb{R}^{+}$ 
where $\hat{\mathcal{Y}}=[0,1]$ and $\mathcal{Y}=\{-1, 1\}$ are the prediction and label domains, respectively. In regret analysis, we are interested in comparing the accumulated loss of the learner with that of the best strategy within a predefined class $\mathcal{H}$ of expert functions $h: \mathbb{R}^d \mapsto \hat{\mathcal{Y}}$.
After $T$ rounds, the {\it pointwise regret} is
\begin{align*}
\mathcal{R}(\hat{y}^T,y^T,\mathcal{H}|\bfx^T)=&\sum_{t=1}^T\ell(\hat{y}_t,y_t)-
\inf_{h\in \mathcal{H}}\sum_{t=1}^T\ell(h(\bx_t),y_t),
\end{align*}
where $\hat{y}_t$ is the prediction based on prior observations $y^{t-1}$ and $\mathbf{x}^t$. 
Throughout, we write $y^t=(y_1, \ldots, y_t) \in \{-1,1\}^T$ and 
$\bx^t=(\bx_1, \ldots, \bx_t)$ for $t\in [T]$.

In this paper, we focus specifically on the \emph{logarithmic loss} 
and consider  general hypothesis class
\begin{equation}
\label{eq-cw}
\mathcal{H}_{p} = \{h_{\mathbf{w}}:  \mathbf{w}\in \mathbb{R}^d\}, \ \ \ \ \mbox{for} \ \ \
h_{\mathbf{w}}(\mathbf{x}) := p(\langle \mathbf{w}, \mathbf{x} \rangle),\text{ for } 
\mathbf{x}\in \mathbb{R}^d
\end{equation}
where $p(w)$  is a function $\mathbb{R}\rightarrow [0,1]$ and
$\langle \mathbf{w}, \mathbf{x} \rangle$ is the scalar product of 
$\mathbf{x}$ and $\mathbf{w}$.  We do assume that $p(w)=p(\la \bw, \bx\ra)$ satisfies some mild conditions discussed in the next section. For example, logistic regression $p(w)=(1+e^{-w})^{-1}$ or the probit function $p(w)=\Phi(w)$, where $\Phi(w)$ is the CDF of the standard normal distribution, belong to $\CH_p$.
However,  we do \emph{not} bound the weights $\mathbf{w} \in \mathbb{R}^d$, and this seems to have rarely  been analyzed in depth, with the exception of \citet{djws26, djws24a, rakhlin2024}. Specifically, we assume that $\|\mathbf{w}\| \leq R \leq \infty$, where $R$ can grow with $T$.
We are interested in the \emph{fixed design} regret $r^R_T(\CH|\bx)$ and its average $\bar{r}_T(\CH|\bx)$ where the feature vector $\mathbf{x}^T$ is known in advance. Specifically, for any given $\mathcal{H}$ and $\mathbf{x}^T$ we define
\begin{equation}
\label{eq-regret-fd1}
r_T^R(\mathcal{H} | \mathbf{x}^T) := \inf_{\hat{y}^T} \sup_{y^T} \mathcal{R}(\hat{y}^T, y^T, \mathcal{H} | \mathbf{x}^T), \ \ \  \mbox{and} \ \  \ \  \bar{r}_T(\CH) := \E_{\bx^T} [r_T(\CH|\bx^T)].
\end{equation}
This notion of the fixed design regret is also known in the literature as \emph{transductive online learning} \citep{cesa2011efficient}. 
We often write $r_T(\bx^T):=r_T^R(\CH| \bx^T)$.

It is well known \citep{jss20,ss20} that the minimax regret $r_T(\bx^T)$ can be studied
through the so called Shtarkov sum defined as
\begin{equation}
\label{eq-shtarkov-R}
S_R(\bx^T)=\sum_{y^T\in\{-1,1\}^T} \sup_{||\bw||\leq R} P(y^T|\bx^T, \bw)
%\vspace{-0.4cm}
\end{equation}
where $P(y^T|\bx^T,\bw)=\prod_{t=1}^T p(y_t \la \bx_t,\bw\ra)$, and then
$r_T^R(\bx^T)=\log S_R(\bx^T).$
However, for technical reasons to study \textit{second order asymptotics}, we need to work with
\emph{regularized} Shtarkov sum and its corresponding regularized regret defined in \cite{djws24a} as:
\begin{equation}
\label{eq-shtarkov-gen}
S_\eps(\bx^T) = \sum_{y^T} \sup_{\bw } P(y^T|\bx^T, \bw)e^{-\eps ||\bw||^2}, \ \ \ \ \ \ 
\mbox{and} \ \ \ \ \  r^\eps_T(\bx^T)= \log S_\eps(\bx^T),
%\vspace{-0.3cm}
\end{equation}
where $\eps > 0$.
% Notice that the optimization 
% $$\bw_\eps^* := \arg_{\bw \in \RR^d} P(y^T|\bx^T, \bw)e^{-\eps ||\bw||^2}$$ 
% is much easier to compute since it is \emph{log-concave} and $||\bw_\eps^*||<\infty$ holds always.  However, unlike the regularization introduced in \cite{three-french20,hazan12}, here we are not aiming to control the computational complexity. Instead, the introduction of regularization is primarily for the sake of analytical considerations (i.e., allowing the existence of the Fourier transform). 
We apply a multi-dimensional Fourier analysis to extract precise asymptotics of the regularized Shtarkov sum for any $\eps \ge (\log T)^9/T^2$. Furthermore, we use Lemma~1 from \cite{djws24a} that connects regularized regret $r^\eps_T(\bx^T)$ and the standard regret
$r_T(\bx^T)$, that is,
\begin{equation}
\label{eq-regeps-reg}
r_{T}^{\epsilon_1}(\mathbf{x}^T) \leq r_{T}^R(\mathbf{x}^T) \leq r_{T}^{\epsilon_2}(\mathbf{x}^T), \ \ \ \mbox{with} \ \ \ 
\epsilon_1 = \frac{2 d \log T}{R^2}, ~ ~ ~  \mbox{and} ~ ~ ~ \epsilon_2 = \frac{1}{R^2}. 
\end{equation}
This demonstrates that the standard and regularized regrets grow at the same asymptotic rate for $R\le T$. In short, precise asymptotics of the regularized regret allow us to extract second-order terms of the standard regret. That is the route we will take in this paper.

\begin{figure}[th]
\begin{center}
\begin{tikzpicture}[x=2.6cm,y=3.4cm, thin/.style={line width=1pt}]
  % axes
  \draw[->] (0,0) -- (2.5,0) node[below] {$\alpha$};
  \draw[->] (0,0) -- (0,1.2);
  \node at (-0.3,0.72) {$\beta$};
  % ticks
  \foreach \x in {0.25,0.5,1,2}
    \draw (\x,0.02) -- (\x,-0.02) node[below,font=\small] {$\x$};
  \foreach \y in {0.5,1}
    \draw (0.02,\y) -- (-0.02,\y) node[left] {$\y$};
  % curve: beta = 0.5 + 0.5*alpha on [0,1], then flat
  \draw[green!70!black,thin] (0,0.5) -- (0.25,0.625);
  \draw[red,line width=2.2pt] (0.25,0.625) -- (1,1);
  \draw[blue,thin]            (1,1) -- (2.35,1);
\end{tikzpicture}
 \caption{Phase transition of the regret growth constant $\beta$ in $r_T \sim \beta d \log T$ for $R = T^\alpha$. In this paper we establish the red curve  $\beta=(\alpha+1)/2-\alpha/d$ in the range $\alpha \in [0.0,1.0]$ for a general class $\mathcal{H}$ with bounded Hessian.
 The lower thin green segment for $\alpha\in [0.0, 0.25]$ for the logistic regression was also proved in \cite{djws24a}. The blue horizontal line for $\alpha \ge 1$ was derived in \cite{djws26} for the logistic regression. }
     \label{fig-regret}
     \end{center}
     \end{figure}
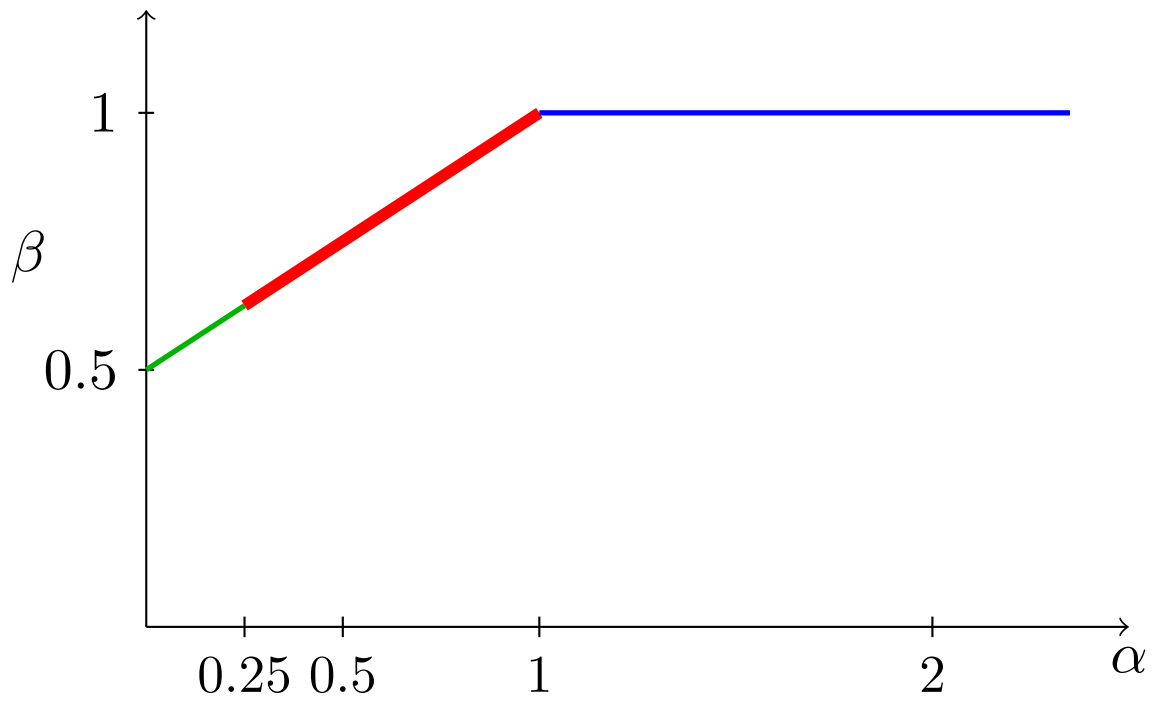

\paragraph{Summary of Contributions}
In this paper, we present precise second-order asymptotics for the 
{\it average} Shtarkov sum and the {\it average}  minimax regret for a large class of logistic-like and probit-like functions. Our contributions are threefold:\\
{\bf 1}. For a {\it general} class $\mathcal{H}$ of functions we derive precise second-order asymptotics of the average regularized Shtarkov sum for $\eps=\Omega((\log T)^9/T^2)$ of the form
$$
\E[S_\eps(\bx^T)]=\left(\frac{T}{2\pi}\right)^{d/2}\int_{\mR^d}
\sqrt{\det(\oB(\bw))}
\, e^{-\eps\|\bw\|^2 }
(1+O(T^{-\beta(d)}))
$$
for some $\beta>0$ where $\oB(\bw)$ is a $d \times d$ matrix that depends on $p(\la \bx, \bw\ra)$ belonging to the class $\mathcal{H}$.  We also obtain the corresponding expansion
for the second moment $\E[S_\eps(\bx^T)^2]$ which allows us to show that
$\E[\log S_\eps(\bx^T) ] \sim \log \left( \E[S_\eps(\bx^T)]  \right)$. 
\\
{\bf 2}. By using a spectral decomposition of $\oB(\bw)$ and corresponding
asymptotics of the eigenvalues we obtain asymptotics of 
$\det (\oB(\bw))$ of the form $\sim C \| \bw \|^{-d-2}$ (for some $C> 0$) which implies
asymptotics of $\E[S_\eps(\bx^T)]$ in terms of $T$ and $\eps$. Due to the 
relation $\E[\log S_\eps(\bx^T) ] \sim \log \left( \E[S_\eps(\bx^T)]  \right)$ 
this implies (for $\eps = \Omega( (\log T)^9/T^2)$) 
\[
\overline r_T^\eps = \E[\log S_\eps(\bx^T) ] = \frac d2 \log T + \frac{d-2}{4} \log \frac{1}{\eps}
+ \log C_d(p) + O(T^{-\beta(d)})
\]
for some $\beta(d)> 0$ and some $C_d(p)$ that depends on $p\in \mathcal{H}$ and hence the structure of the hypothesis class $\mathcal{H}$.
\\
{\bf 3}. By applying Lemma~1 from \cite{djws24a} and the asymptotic formula
for $\overline r_T^\eps$ we  obtain the corresponding second-order terms 
for the average regret as a function of $R$, namely
$$
 \frac d2 \log T + \frac{d-2}2 \log R - \frac{d-2}4 \log (2 d \log T) + \log C_d(p)
 \le \overline r_T^R \le \frac d2 \log T + \frac{d-2}2 \log R + \log C_d(p)
 $$
 for $R =O({T/(\log T)^{4.5}})$. Observe that even for the 
 logistic regression class, we extended its asymptotics from $R = O(T^{1/4})$ to 
 $R = O({T/(\log T)^{4.5}})$ (see also Figure~\ref{fig-regret}). This solves the open problem posed in \cite{djws24a}.
 In particular, for $R=T^\alpha$ with $0 <\alpha < 1$ we obtain that the average regret grows linearly with $\alpha$, that is, for $\alpha\le 1$
 $$
 \bar{r}_T^{R} = \left(\frac{d}{2}  (1+\alpha) - \alpha\right)\log T+O(\log \log T).
 $$
 Previously, in \cite{djws24a} this expression was known only for logistic regression and $\alpha\le 1/4$, as graphically represented in Figure~\ref{fig-regret}. 
 We recall that for $T\le R \le \infty$ the behaviour of the expected regret stays
 about $d\log T$ \citep{djws26}, so we cover (almost) 
 the whole range (just excluding the change of behaviour around $R \approx T$).
% \begin{figure}[th]
% \begin{center}
% \begin{tikzpicture}[x=2.6cm,y=3.4cm, thin/.style={line width=1pt}]
%   % axes
%   \draw[->] (0,0) -- (2.5,0) node[below] {$\alpha$};
%   \draw[->] (0,0) -- (0,1.2);
%   \node at (-0.3,0.72) {$\beta$};
%   % ticks
%   \foreach \x in {0.25,0.5,1,2}
%     \draw (\x,0.02) -- (\x,-0.02) node[below,font=\small] {$\x$};
%   \foreach \y in {0.5,1}
%     \draw (0.02,\y) -- (-0.02,\y) node[left] {$\y$};
%   % curve: beta = 0.5 + 0.5*alpha on [0,1], then flat
%   \draw[green!70!black,thin] (0,0.5) -- (0.25,0.625);
%   \draw[red,line width=2.2pt] (0.25,0.625) -- (1,1);
%   \draw[blue,thin]            (1,1) -- (2.35,1);
% \end{tikzpicture}
%  \caption{Phase transition of the regret growth constant $\beta$ in $r_T \sim \beta d \log T$ for $R = T^\alpha$. In this paper we establish the red curve  $\beta=\alpha/2+1/2$ in the range $\alpha \in [0.0,1.0]$ for a general class $\mathcal{H}$ with bounded Hessian.
%  The lower thin red segment for $\alpha\in [0.0, 0.25]$ for logistic regression was also proved in \cite{djws24a}. The blue horizontal line for $\alpha \ge 1$ was derived in \cite{djws26} for the logistic regression. }
%      \label{fig-regret}
%      \end{center}
%      \vspace{-0.5in}
% \end{figure}

\paragraph{Related Work}
In universal coding, the minimax regret under logarithmic loss is given by the
Shtarkov sum \citep{shtarkov1987}. For smooth parametric classes over a bounded
parameter set it admits the precise expansion of \cite{rissanen1996,clarke1990},
and analytic-combinatorics refinements go back to \cite{drmota2004}.
Logistic-type experts have been studied extensively under various formulations
of regret, mostly with bounded weights
\citep{kakade2005bayes,mcmahan2012,hazan14,rakhlin2015sequential,foster18,shamir2020logistic,bilodeau2020,jezequel2020,agarwal2022,wu2022precise,wgs26};
see \citet{cesabianchi2006} for background. For the \emph{sequential} regret,
where both $\bx^T$ and $y^T$ are chosen adaptively, the minimax regret is at most
$(d/2)\log(TR^2/d)$ for any weight range $R$
\citep{foster18,shamir2020logistic,wu2022precise}. This bound becomes vacuous as
$R\to\infty$. Unbounded comparators are also central in parameter-free and
scale-free online learning \citep{orabona2016,mayo2022}, but not at the precision
considered here.
For the \emph{fixed design} (transductive) regret \citep{kakade2005transductive},
lower bounds of order $(d/2)\log(T/d^2)$, independent of $R$, are known
\citep{shamir2020logistic,wu2022precise,mayo2022}; related expected-regret notions
are studied in \cite{wu2023expected}. Recently, \cite{djws26} showed that the
fixed design regret is at most $2d\log T$ for a general \emph{monotone class}
even with $R=\infty$, and equals $(1+o(1))d\log(T/d)$ for logistic regression.
The transition from $(d/2)\log T$ to $d\log T$ as $R$ grows has been
characterized \emph{precisely} only in \cite{djws24a}, for logistic regression
and $R=O(T^{1/4})$. Unbounded weights were also treated in \cite{rakhlin2024},
though without precise asymptotics. To the best of our knowledge,
\cite{djws24a,djws26} are the only works giving precise fixed design regret with
unbounded weights. We extend these results to general class of  functions, including
probit, and to the full range $R=O(T/(\log T)^{4.5})$. This extension requires
substantially sharper tail estimates for the Fourier representation of the
Shtarkov sum.

\section{Main Result}
\label{sec:main}

The main goal of this paper is to estimate the average regret $\bar{r}_T^R$ for $||\bw||< R$.
Throughout we assume that the vectors $\xx_1,\ldots,\xx_T$ are iid random vectors
$\XX_1,\ldots, \XX_T$ that
%follow a probability distribution over bounded support. In what follows we assume that $\XX$ is
are uniformly distributed in the unit ball. %This simplifies several of our computations. %However, they can be directly extended to rotation invariant distributions
%with a sufficiently fast decreasing tail (for example as $O(e^{- c\|{\bf x}\|})$ for some 
%constant $c> 0$ but requires substantially more technical work).

We focus specifically on the \emph{logarithmic loss} 
defined  over a hypothesis class of experts
$$
\mathcal{H}_{p} = \{h_{\mathbf{w}}:  \mathbf{w}\in \mathbb{R}^d\}, \ \ \ \ \mbox{for} \ \ \
h_{\mathbf{w}}(\mathbf{x}) := p(\langle \mathbf{w}, \mathbf{x} \rangle),\text{ for } \mathbf{x}\in \mathbb{R}^d.
$$
We shall study a general class of functions $p(w)$ with bounded first and second derivatives; for example, logistic regression $p(w)=(1+e^{-w})^{-1}$ or probit function $p(w)=\Phi(w)$  
(where $\Phi(w)$ is the CDF of the standard normal distribution). 
The logistic case was discussed in \cite{djws24a}. All necessary calculations for logistic-like functions can
be also done in a slightly more general framework:
\begin{itemize}
\item[\textbf{(H)}] The function $p(w)$ satisfies $1-p(w) = p(-w)$ and $-\log p(w)$ is convex with bounded first and second derivatives. Furthermore, 
$((\log p(u))' u)' \sim -c e^{-\gamma u} u^{\delta}$
for $u\to\infty$ for some $c,\gamma>0,\delta \ge 1$, 
$((\log p(u))' u)' \sim \kappa$ for $u\to - \infty$ for some $\kappa > 0$,
and $((\log p(u))'u)'' \ne 0 $ for all zeros of $((\log p(u))'u)'$ that are only finitely many.
\end{itemize}
Clearly, the logistic functions $p(w)=(1+e^{-w})^{-1}$ satisfy all assumptions 
(with $c = \gamma = \delta = \kappa = 1$). Note that the probit case 
$p(w) = \Phi(w)$ does not satisfy (H). It only satisfies the conditions
$1-p(w) = p(-w)$ and that $-\log p(w)$ is convex. However, the derivatives are not
bounded and the other conditions are not satisfied, either. Actually the
tail behaviour of $\Phi(w)$ is completely different from the exponential tail
behaviour for $p(w)$ that satisfy (H). This makes the analysis even more
challenging and interesting.

The main result of this paper is formulated next. We delay
the proof to Section~\ref{sec:analysis} for $p(w)$ that satisfies (H),
while the probit case is discussed in the Appendix.

\begin{theorem}
\label{th:main}
Let $\bw  \in \RR^d$ and $\eps>0$. Assume that features $\bx_t$ are iid, 
generated by a uniform distribution over the $d$-dimensional ball $\mathcal{B}_d$. 
Suppose further that $p\in \CH_p$ satisfying (H) or that $p(w) = \Phi(w)$. 
Then for $1 \le R\leq O(T/\log^{4.5}T)$ we have for the 
expected minimax regret
\begin{equation}
     \label{eq-rbar}
\bar{r}_T^R= \frac d2 \log T + \max\left(0,\frac{d-2}2\right) \log R  + O(\log\log T).
 % \le \overline r_T^R \le \frac d2 \log T + \frac{d-2}2 \log R + O(1)
 \end{equation}
\end{theorem}

The proof follows from two propositions that we state now and prove below and 
in the Appendix. The roadmap of the proof was partially outlined in the introduction: We first analyze the generalized Shtarkov sum $S_\eps(\bx^T)$ defined in (\ref{eq-shtarkov-gen}) using a multidimensional Fourier analysis resulting in the following proposition.

\begin{proposition}
\label{theomain1}
Under the same assumptions as in Theorem~\ref{th:main} for $\eps = 
\Omega( (\log T)^9/T^2)$ there exists $\beta(d)>0$ such that
%Under assumption (H) for all $1/2<\alpha<1$  and all $\bx^T$  for
%$||\bw||=o(1/\sqrt{\eps})$ we have
\begin{equation}
\label{eq-ES}
\E[S_\eps(\bx^T)]=\left(\frac{T}{2\pi}\right)^{d/2}\int_{\mR^d}
\sqrt{\det(\oB(\bw))}
%e^{-\eps\|\bw\|^2 -\frac{2\eps^2}{T}\langle\bw|\oB(\bw)^{-1}\bw\rangle}d\bw\times 
\, e^{-\eps\|\bw\|^2 }
(1+O(T^{-\beta(d)}))
%(1+O(d^{3/2}\log T /\sqrt{T})).
\end{equation}
with 
\begin{equation}
 \label{eqBw}
\oB(\bw)= \frac 1{{\rm Vol}(\mathcal{B}_d)}  \int_{\mathcal{B}_d} \frac{[p'(\xw)]^2}{p(\langle \xx_t,\ww \rangle )p(-\xw)}\bx\otimes\bx d\bx,  
\end{equation}
where $\bx \otimes \bx=\bx \bx^\tau$ is the tensor product of $\bx_t$
with $\tau$ denoting the transpose.
\parsec
Furthermore (see Appendix~\ref{app-second}),
\begin{equation}
\label{eq-ES2}
\E[S_\eps(\bx^T)^2] = \E[S_\eps(\bx^T)]^2 (1 + O(T^{-\beta(d)})).
\end{equation}
%which implies that
%\begin{align}
%\label{eq-logS}
%\bar{r}^\eps_T  & = \E \left[\log S_\eps(\bX^T) \right]  = \log \E[S_\eps(\bX^T)]
%(1 + O(T^{-\beta(d)})) 
%=\frac{d}{2} \log T +\log C_d(\eps) + 
%O((\log T)T^{-\beta(d)})
%O(\frac{d^{3/2}}{\sqrt{T}}) 
%\nonumber
%\end{align}
%where 
%$
%C_d(\eps)=\int_{\mR^d}
%\sqrt{\det(\oB(\bw))}
%%e^{-\eps\|\bw\|^2 -\frac{2\eps^2}{T}\langle\bw|\oB(\bw)^{-1}\bw\rangle}
%\, e^{-\eps\|\bw\|^2 }
%\,d\bw .
%$
%%for $\eps\gg 1/T$.
\end{proposition}

Before we proceed, we first briefly indicate how Proposition~\ref{theomain1} 
establishes 
\begin{equation} \label{eqElog}
\E \left[\log S_\eps(\bX^T) \right]  = \log \E[S_\eps(\bX^T)]
(1 + O(T^{-\beta(d)})).    
\end{equation}

In order to simplify the notation
we set $S = S_\eps(x^T)$. 
By Jensen's inequality we directly have
$\E[\log S] \le \log \E[S]$. Thus, it is sufficient to obtain a lower bound.
Observe that (\ref{eq-ES2}), proved in Appendix~\ref{app-second},  implies 
%$\E[S^2] = (\E[S])^2 (1 + O(T^{-\beta}))$. This also means that
$\var[S] = O((\E[S])^2 T^{-\beta})$.
%which leads to a proper upper bound for $\E[\log S]$.
Then  Chebyshev's inequality 
\[
\mathbb{P}\left[ \left| \frac{S}{\E[S]} - 1 \right| \ge \frac 12 \right] \le 4 \frac{\var[S]}{(\E[S])^2} 
= O(T^{-\beta})
\]
can be used to obtain the lower bound
$\E[\log S] \ge \log \E[S](1 + O(T^{-\beta(d)}))$.

The second main result needed to prove Theorem~\ref{th:main} is presented next.
%, with the proof delayed to the Appendix.

\begin{proposition}
\label{lem1-0}
Suppose that the matrix $\oB(\bw)$ is given by (\ref{eqBw}). 
Then, as $\|{\bf w}\| \to \infty$,  we have
\begin{equation}\label{eqlem1-0}
    \det(\oB(\bw)) =
    %\frac{v_{d-1}}{v_d} \frac{\pi^2}{3(d+2)^{d-1}} 
    A_d(p)\|\bw\| ^{-d-2}
    \left( 1 + O( \|\bw\| ^{-2} ) \right),
\end{equation}
where
\[
A_d(p) = \left(\frac{2v_{d-1}}{v_d}\right)^d \frac{1}{(d+1)^{d-1}}q^*(1)^{d-1} q^*(3).
\]
Here $v_d = {\pi^{d/2}}/{\Gamma\left( \frac d2 +1 \right)} = {\rm Vol}(\mathcal{B}_d)$ denotes
the volume of the unit ball $\mathcal{B}_d$ and 
$q^*(s) = \int_0^\infty q(w)w^{s-1}dw$ the Mellin transform
of the function $q(w) = p'(w)^2/(p(w)p(-w))$.
\end{proposition}
For example, for the logistic function we have
$A_d(p)= \left( \frac{v_{d-1}}{v_d}\right)^d \frac{\pi^2}{3(d+1)^{d-1}}$.

Given Propositions~\ref{theomain1} and \ref{lem1-0} we show below how to establish the 
following asymptotic properties (which will then also lead to 
Theorem~\ref{th:main}).

\begin{proposition}
\label{theomain2}
%Suppose that Theorem~\ref{theomain1} holds for  $\eps\gg T^{-1/2}$.
Under assumptions of Theorem~\ref{th:main} we have,
as $\eps\to 0$ but $\eps\gg (\log T)^9 T^{-2}$,
%$$
\begin{equation}
    \label{eq-ES4}
\E[S_\eps(\bx^T)] = \left\{ \begin{array}{ll}
T^{\frac d2} {C}_d(p) \left( \eps^{-\frac d4 + \frac 12} + O(1) \right)(1+O(T^{-\beta(d)}))
& ~ ~ ~
\mbox{$d\ge3$,} \\
%\\
T^{1/2} \left( \frac 1{\sqrt{2\pi}} \int_{-\infty}^\infty
\sqrt{ \int_{-1}^1 \frac{[p'(x)]^2}{p(x)p(-x)} x^2 dx }\, dw + O(\eps^{\frac 14}) \right) (1 +O(T^{-\beta(1)}))
& ~ ~ ~ \mbox{$d=1$,} \\
T \sqrt{ \frac {A_2\pi} {2}} \left( \log \eps^{-1} + O(1) \right) (1+O(T^{-\beta(2)}))
& ~ ~ ~
\mbox{$d=2$,}
\end{array}
\right.
\end{equation}
%$$
where
\[
{C}_d(p) = (2\pi)^{-\frac d2} \sqrt{ A_d(p)}
\frac{d v_d}{2} \Gamma\left( \frac{d-2}4 \right).
\]
%$\E[S^\eps_T(\bx^T)]=\Theta(T^{\frac d2} \eps^{-\frac d4 + \frac 12})$ for $d>3$ and (i) $\E[S^\eps_T(\bx^T)]=\Theta(T^{1/2})$ for $d=1$;
%(ii) $\E[S^\eps_T(\bx^T)]=\Theta(T \eps^{-1/4})$ for $d=2$. 
In particular, for $d\ge 3$ and $\eps=\Theta(T^{-2\alpha})$ with $0<\alpha< 1$, we have 
\begin{equation}
    \label{eq-alpha-bar}
\bar{r}_T^{\eps} = \E \left[\log S_\eps(\bX^T) \right] = \left[\left(\frac{1}{2}+\frac{\alpha}{2}\right)d - \alpha \right]\log T+O(1).
\end{equation}
\end{proposition}

\begin{proof}
Proposition~\ref{theomain2} follows from Propositions~\ref{theomain1} and \ref{lem1-0}.
We only do the calculations for $d\ge 3$. The cases $d=1$ and $d=2$ are then 
simple variants.
By Proposition~\ref{lem1-0} we have for $\|\bw \| \ge 1$
\[
\det(\oB(\bw)) =A_d(p) \|\bw\| ^{-d-2}
    \left( 1 + O( \|\bw\| ^{-2} ) \right).
\]
Consequently we obtain (with $s_d = d v_d$ denoting the surface measure
of the $d$-dimensional unit ball)
\begin{align*}
\int_{{\mathbb{R}}^d}   \sqrt{\det \oB(\bw)} e^{-\eps \|\bw\|^2} d\bw & =
\int_{ \|\bw \| \ge 1}   \sqrt{\det \oB(\bw)} e^{-\eps \|\bw\|^2} d\bw  + O(1) \\
&= \sqrt{A_d(p)} \int_{ \|\bw \| \ge 1} 
\|\bw\|^{-\frac{d+2}{2}}  \left( 1 + O( \|\bw\| ^{-2} ) \right)e^{-\eps \|\bw\|^2} d\bw  + O(1) \\
&= s_d\sqrt{A_d(p)} \int_{ 1}^\infty 
r^{d-1-\frac{d+2}{2}}  \left( 1 + O( r^{-2} ) \right)e^{-\eps r^2} d r  + O(1) \\
&= \frac{s_d}2 \sqrt{A_d(p)} \eps^{-\frac d4+\frac 12}
\int_{\eps}^\infty v^{\frac d4-\frac 32} (1 + O(v^{-1} \eps )) e^{-v}\,dv + O(1) \\
&= \frac{s_d}2 \sqrt{A_d(p)} \eps^{-\frac d4+\frac 12}
\int_{0}^\infty v^{\frac d4-\frac 32} e^{-v}\,dv + O(1) \\
&= \frac{s_d}2 \sqrt{A_d(p)} \Gamma\left( \frac{d-2}4 \right)  \eps^{-\frac d4+\frac 12} + O(1),
\end{align*}
where we have used the substitution $\eps r^2 = v$ and the property that
$
\int_0^\eps v^{\frac d4-\frac 32} e^{-v} dv = O(\eps^{\frac d4-\frac 12}).
$
This establishes (\ref{eq-ES4}), and with the help of (\ref{eqElog})
we directly get (\ref{eq-alpha-bar}).
\end{proof}

The {\bf proof of Theorem~\ref{th:main}} is now immediate.
We just use (\ref{eq-alpha-bar}), and after setting 
$\eps=1/R^2$ and invoking (\ref{eq-regeps-reg}) we are done.
\section{Analysis and Preliminary Results}
\label{sec:analysis}

In order to prove Theorem~\ref{th:main} we just have to prove
Propositions~\ref{theomain1} and \ref{lem1-0}. Whereas Proposition~\ref{lem1-0}
is a direct generalization of a corresponding property from \cite{djws24a}, the
proof of Proposition~\ref{theomain1} requires a lot of preliminaries.
In what follows we will comment on the main steps that are used to 
obtain this result in the case, where hypothesis (H) is satisfied
(here we refer to \cite{djws24a} for more details).
The probit case ($p(w) = \Phi(w)$) requires an even more technical
analysis since the tail of $p(w) = \Phi(w)$ is much smaller than
in the case of hypothesis (H). This will be detailed in the Appendix~\ref{app-probit}.

Note that we significantly extend the results of \cite{djws24a}. First we extend
the logistic case $p(w) = 1/(1+e^{-w})$ to hypothesis (H). More importantly,
we extend the range from  $\varepsilon = \Omega(T^{-1/2})$ to
$\varepsilon = \Omega( (\log T)^9/T^2)$ which fills the gap that was left in \cite{djws24a}.
Finally, we can also handle the probit case.

\subsection{Fourier Representation of the Shtarkov Sum}

Our objective is then to find precise asymptotics for the generalized Shtarkov sum $S_\eps(\bx^T)$ as defined in (\ref{eq-shtarkov-gen}). Note that for any $y^T$ and 
$\bx^T$ we have for any $\eps>0$
\begin{equation}
\label{eq-py}
P(y^T|\xx^T,\ww) = \prod_{t=1}^T p(y_t \langle \xx_t,\ww \rangle) ~ ~ ~ ~ ~  \mbox{and} ~ ~ ~ ~ 
P_\varepsilon(y^T|\xx^T,\ww) = \prod_{t=1}^T p(y_t \langle \xx_t,\ww \rangle) 
e^{-\varepsilon \| \ww\|^2}. 
\end{equation}
We  define $L(y^T|\bx^T,\bw)=- \log P(y^T|\bx^T,\bw)$ and
$L_\varepsilon(y^T|\xx^T,\ww)=L(y^T|\xx^T,\ww)  + \varepsilon \|\ww\|^2$.
%Our goal is the analyze precisely the Shtarkov sum $S_\eps(\bx^T)$.
%defined in (\ref{eq-shtarkov-gen}). 
% We now focus on functioins $p \in \CH_p$ satisfying (H). WE have
Then
$$
\nabla L_\varepsilon(y^T|\xx^T,\ww) = - \sum_{t=1}^T \frac{ p'(y_t \langle \xx_t,\ww \rangle )}{p(y_t \langle \xx_t,\ww \rangle )}
\, 
y_t \,\xx_t+ 2 \varepsilon \ww  
$$
and %{\bf SPA: change it}
\begin{align}
%\nabla L_\varepsilon(y^T|\xx^T,\ww) &= - \sum_{t=1}^T p(-y_t \langle \xx_t,\ww \rangle )\, 
%y_t \,\xx_t+ 2 \varepsilon \ww  \nonumber \\
\nabla^2 L_\varepsilon(y^T|\xx^T,\ww) &= \sum_{t=1}^T 
\frac{[p'(y_t\langle \xx_t,\ww \rangle )]^2 - 
p''(y_t\langle \xx_t,\ww \rangle ) p(y_t\langle \xx_t, \ww \rangle )
}
{p^2(y_t\langle \xx_t, \ww \rangle )}
\,\xx_t \otimes \xx_t + 2 \varepsilon {\bf I},
\label{eqsecond}
\end{align}
where $\xx \otimes \xx$ denotes the matrix $(x_ix_j)_{1,\le i,j\le d}$ 
and ${\bf I}$ the identity matrix.

To study the Shtarkov sum, %and ultimately the minimax regret, 
we need a better understanding of the optimal $\bw^*_\eps$ defined as
$
\bw^*_\eps= \arg \min_{\ww\in {\mathbb{R}}^d} L_\varepsilon(y^T|\xx^T,\ww)
$
which is the (unique) solution of the equation
$\nabla L_\varepsilon(y^T|\xx^T,\ww) = {\bf 0}$.
Similarly, for every ${\bf a} \in {\mathbb{R}}^d$ the equation
\begin{equation}\label{eqLa}
\nabla L_\varepsilon(y^T|\xx^T,\ww) = {\bf a}
\end{equation}
has a unique solution $\bw^*_\eps(\ba)$. This follows from
hypothesis (H), namely from the convexity assumption of $\log p(w)$ 
and from the tail estimates.
Furthermore, if we denote
$G_{y^T|\xx^T,\varepsilon}(\ww) := \nabla L_\varepsilon(y^T|\xx^T,\ww)$, then we have
$\ww_\varepsilon^* = G_{y^T|\xx^T,\varepsilon}^{-1}({\bf 0})$.
%Note that $\bw^*$ can be infinite, but $\bw^*_\eps<\infty$.

We shall analyze the Shtarkov sum via a multidimensional Fourier transform method which we can prove to exist as in \cite{djws24a}. For convenience we set
\[
h_{y^T|{\bf x}^T}({\bf a}) = 
P(y^T|{\bf x}^T,G_{y^T|{\bf x}^T}^{-1}({\bf a})) 
e^{-\varepsilon \|G_{y^T|{\bf x}^T}^{-1}({\bf a})\|^2}.
\]
By assumption (H) it follows that (for given $y^T$, $x^T$, and $\varepsilon>0$)
\begin{equation} \label{eqG-1a}
\limsup_{\|{\bf a}\|\to \infty} \frac{|G_{y^T|{\bf x}^T}^{-1}({\bf a})|}{\|{\bf a}\|} > 0.
\end{equation}
Actually this also holds in the probit case. Hence, the Fourier transform
\[
\tilde h_{y^T|\xx^T}({\bf z}) = \int_{{\mathbb{R}}^d} h_{y^T|\xx^T}({\bf a}) 
e^{-i\langle {\bf a}, {\bf z} \rangle }\, d{\bf a}
=  \int_{{\mathbb{R}}^d}  \exp\left( 
- L_\varepsilon(y^T|\xx^T,G_{y^T|\xx^T,\varepsilon}^{-1}({\bf a})) \right)
e^{-i\langle {\bf a}, {\bf z} \rangle }\, d{\bf a}
\]
of $h_{y^T|\xx^T}({\bf a})$ exists and  the inverse Fourier transform 
has an absolute convergent integral %representation
\[
h_{y^T|\xx^T}({\bf a}) = \frac 1{(2\pi)^d}
\int_{{\mathbb{R}}^d} \tilde h_{y^T|\xx^T}({\bf z}) e^{i\langle {\bf a}, {\bf z} \rangle }\, 
d {\bf z} .
\]
Actually we will only need $h_{y^T|\xx^T}({\bf 0})$ since
\[
\sup_{\ww\in{\mathbb{R}}^d}  P_\varepsilon(y^T|\xx^T,\ww) 
= P_\varepsilon(y^T|\xx^T,G_{y^T|\xx^T,\varepsilon}^{-1}({\bf 0}))
= h_{y^T|\xx^T}({\bf 0}).
\]

% Observe that by (\ref{eqLa}) (for $\ww = G_{y^T|\xx^T,\varepsilon}^{-1}({\bf a})$)
% we have 
% $$
% {\bf a} = - \sum_{t=1}^T p \left(- y_t \langle \xx_t,\ww \rangle \right) y_t \xx_t
% + 2\varepsilon \ww 
% = O(1) + 2\varepsilon \ww.
% $$
% Note that the $O(1)$-term depends on $y^T$ and $\xx^T$.
% %but at the moment we assume that
% %%y^T, \xx^T$ are fixed and do not vary.
% Thus 
% $
% G_{y^T|\xx^T,\varepsilon}^{-1}({\bf a}) = \frac 1{2\varepsilon} {\bf a} + O(1)
% $
% which directly implies that
% \begin{equation}\label{eqhest}
% h_{y^T|\xx^T}({\bf a}) = O\left( e^{-\frac 1{4\varepsilon} \| {\bf a} \|^2 } \right).
% \end{equation}
% Hence the Fourier transform $\tilde h_{y^T|\xx^T}({\bf z})$ certainly exists since (\ref{eqhest}) implies  absolute convergence of the corresponding integral.
% Furthermore, we establish in Appendix~\ref{app-fourier} the upper bound
% \[
% \tilde h_{y^T|\xx^T}({\bf z}) = O\left( |z_1|^{-k_1} \cdots |z_d|^{-k_d} \right)
% \]
% for all non-negative integers $k_1,\ldots, k_d$ 
% which implies that the inverse Fourier transform is given by 
% \[
% h_{y^T|\xx^T}({\bf a}) = \frac 1{(2\pi)^d}
% \int_{{\mathbb{R}}^d} \tilde h_{y^T|\xx^T}({\bf z}) e^{i\langle {\bf a}, {\bf z} \rangle }\, 
% d{\bf z}.
% \]
Consequently we can proceed to evaluate the
Shtarkov sum as follows:
\begin{align*}
\sup_{\ww\in{\mathbb{R}}^d} & P_\varepsilon(y^T|\xx^T,\ww) 
= P_\varepsilon\left( y^T|\xx^T, G_{y^T|\xx^T,\varepsilon}^{-1}({\bf 0}))  \right) 
= \exp\left( -L_\varepsilon(y^T|\xx^T, G_{y^T|\xx^T,\varepsilon}^{-1}({\bf 0}))    \right) \\
& %= h_{y^T|\xx^T}({\bf 0}) 
= (2\pi)^{-d} \int_{{\mathbb{R}}^d} \tilde h_{y^T|\xx^T}({\bf z}) \, d{\bf z} 
= (2\pi)^{-d} \int_{{\mathbb{R}}^d}
\int_{{\mathbb{R}}^d} h_{y^T|\xx^T}({\bf a}) e^{-i\langle {\bf a}, {\bf z} \rangle }\, d{\bf a}
    \, d{\bf z} \\
&= (2\pi)^{-d} \int_{{\mathbb{R}}^d}
\int_{{\mathbb{R}}^d} \exp\left( - L_\varepsilon(y^T|\xx^T,G_{y^T|\xx^T,\varepsilon}^{-1}
({\bf a})) \right)
 e^{-i\langle {\bf a}, {\bf z} \rangle }\, d{\bf a}
    \, d{\bf z} \\
%&= (2\pi)^{-d} \int_{{\mathbb{R}}^d}
%\int_{{\mathbb{R}}^d} \exp\left( - L_\varepsilon(y^T|\xx^T,\ww) \right)
 %e^{-i\langle \nabla L_\varepsilon(y^T|\xx^T,\ww), {\bf z} \rangle }
%\det\left( \nabla^2 L_\varepsilon(y^T|\xx^T,\ww) \right)  \, d\ww
    %\, d{\bf z} \\
= & (2\pi)^{-d} \int_{{\mathbb{R}}^d}
\int_{{\mathbb{R}}^d} P(y^T|\xx^T,\ww)
 e^{-i\langle \nabla L(y^T|\xx^T,\ww), {\bf z} \rangle } e^{-\varepsilon \|\ww\|^2  
-2 i\varepsilon \langle \ww,{\bf z} \rangle }
\det\left( \nabla^2 L_\varepsilon(y^T|\xx^T,\ww) \right)  \, d\ww
    \, d{\bf z}
\end{align*}
where we have used the substitution ${\bf a} = G_{y^T|\xx^T,\varepsilon}(\ww)
= \nabla L_\varepsilon(y^T|\xx^T,\ww)$.
To complete our derivation, we observe that
the determinant $\det\left( \nabla^2 L_\varepsilon(y^T|\xx^T,\ww) \right)$
contains in each of its $d^2$ entries a sum of the form $\sum_{t=1}^T [..]$. In order to 
proceed further we use the explicit formula for the determinant and extend
all these $d^2$ sums (where we have to use $d^2$ different indices $t =1, \ldots, T$).
Nevertheless each summand of the expanded determinant 
depends at most on $d$ different $y_t$'s. Thus, $T-d$ 
$y_t$'s do not depend on this summand. Suppose that these are the first 
$T-d$ components. Thus, by summing over $y^{T-d}$ we can use the following
simplification:
$$
\sum_{y^{T-d}\in \{-1,1\}^{T-d}} P(y^{T-d}|\xx^{T-d},\ww) \exp \left( - i \langle 
\nabla L(y^T|\xx^{T-d},\ww), {\bf z} \rangle \right)
= \prod_{t=1}^{T-d}  f(\ww,\xx_t,{\bf z}),
$$
where $f(\ww,\xx,{\bf z})$ denotes 
%({\bf SPA: change it}
\begin{equation}
\label{eq-f}
f(\ww,\xx,{\bf z}) = p(\langle \xx, \ww \rangle) e^{-i \frac{p'(\langle \xx, \ww \rangle)}{p(\langle \xx_t,\ww \rangle )}\, 
\langle \xx, {\bf z} \rangle  }
+ p(-\langle \xx, \ww \rangle) 
e^{i \frac{p'(-\langle \xx, \ww \rangle) }{p(-\langle \xx_t,\ww \rangle )}\, \langle \xx, {\bf z} \rangle}.
\end{equation}

For example, if $d=1$ this leads to the representation
\begin{align}
    &S_\varepsilon(x^T) = \sum_{y^T}  \sup_w P(y^T|x^T,w) e^{-\varepsilon w^2} \nonumber \\
    &= \frac{1}{2\pi } \int_{-\infty}^{\infty} \int_{-\infty}^{\infty} 
  \sum_{y^T}  P(y^T|x^T,w) e^{-\varepsilon w^2} e^{-i \frac{\partial }{\partial w} L_\varepsilon(y^T|x^T,w) z} \frac{\partial^2 }{\partial w^2} L_\varepsilon(y^T|x^T,w) \, dw\, dz \nonumber \\
  &= \sum_{s=1}^T 
  \frac{1}{2\pi } \int_{-\infty}^{\infty} \int_{-\infty}^{\infty} 
  \sum_{y^T}  P(y^T|x^T,w) e^{-\varepsilon w^2} e^{-i \frac{\partial }{\partial w} L_\varepsilon(y^T|x^T,w) z} \left( \frac{p'(y_sx_s w)^2}{p(x_s w)^2}  - \frac{p''(y_sx_s w)}{p(y_sx_s w)} 
\right) x_s^2 \, dw\, dz \nonumber \\
&+ 2 \varepsilon 
  \frac{1}{2\pi } \int_{-\infty}^{\infty} \int_{-\infty}^{\infty} 
  \sum_{y^T}  P(y^T|x^T,w) e^{-\varepsilon w^2} e^{-i \frac{\partial }{\partial w} L_\varepsilon(y^T|x^T,w) z}  \, dw\, dz \nonumber \\
&= \sum_{s=1}^T
  \frac{1}{2\pi } \int_{-\infty}^{\infty} \int_{-\infty}^{\infty} 
  \prod_{1\le t\le T, t\ne s}  f(x_t, z,w) \ 
p(y_sx_s w) \exp\left(i \frac{p'(y_tx_t w)}{p(y_tx_t w)} x_tz \right)  \nonumber \\
& \qquad \qquad \qquad \qquad \qquad \qquad 
  \left( \frac{p'(y_sx_s w)^2}{p(y_sx_s w)^2}  - \frac{p''(y_sx_s w)}{p(y_sx_s w)} \right) x_s^2 
  e^{-\varepsilon w^2} e^{-2i \varepsilon w z} \, dw\, dz  \label{eq-shtarkov-integral} \\
  &+ 2 \varepsilon 
  \frac{1}{2\pi } \int_{-\infty}^{\infty} \int_{-\infty}^{\infty} 
   \prod_{1\le t\le T}  f(x_t, z,w)   e^{-\varepsilon w^2} e^{-2i\varepsilon w  z}  \, dw\, dz.
\nonumber 
\end{align}
By assuming that $X^T = (X_1,\ldots, X_T)$ are iid  we find for $d=1$ the
expected Shtarkov sum
\begin{align}
    \mathbb{E}[S_\varepsilon(X^T)  ] 
    &= \frac{T}{2\pi}\int_{-\infty}^{\infty} \int_{-\infty}^{\infty}  
    \overline f(w,z)^{T-1} B(w,z)  e^{-\varepsilon w^2} e^{-2i\varepsilon w  z}  \, dw\, dz 
    \label{eq-average-S}\\
    &+ \frac{2\varepsilon}{2\pi }
    \int_{-\infty}^{\infty} \int_{-\infty}^{\infty} 
     \overline f(w,z)^{T} e^{-\varepsilon w^2} e^{-2i\varepsilon w  z}  \, dw\, dz,  
     \nonumber
\end{align}
where $\overline f(w,z)$ abbreviates
\[
\overline f(w,z) = \mathbb{E}[ f(X,w,z)] 
= \mathbb{E} \left[  
p(X w) \exp\left( -i \frac{p'( X w)}{p(x w)} X z \right)  
 + p(-X w) \exp\left(i \frac{p'(-X  w)}{p(-X w)} X z   \right)
\right]
\]
and $B(w,z)$ is given by
\begin{align*}
    B(w,z) &= \mathbb{E}\left[ 
    p(X w) \exp\left(-i \frac{p'(X w)}{p(X w)} Xz \right)
  \left( \frac{p'(X w)^2}{p(X w)^2}  - \frac{p''(X w)}{p(X w)} \right) X^2 
    \right] \\
    &+ \mathbb{E}\left[ 
    p(-X w) \exp\left(i \frac{p'(-X w)}{p(-X w)} Xz \right)
  \left(  \frac{p'(-X w)^2}{p(-X w)^2}  - \frac{p''(-X w)}{p(-X w)} \right) X^2 
    \right]. 
\end{align*}
Note that
\begin{align} \label{eqBw-2}
B(w,0) = \overline B(w) 
    = \mathbb{E}\left[ \frac{p'(X w)^2}{p(X w)p(-Xw)} X^2  \right] .    
\end{align}

If $d>1$, then a more complicated expansion holds. However, the
first term is still of the form
\[
\frac{T^d}{(2\pi)^d }\int_{{\mathbb R}^d}\int_{{\mathbb R}^d} 
    \overline f({\bf w},{\bf z})^{T-d} \det ( {\bf B}({\bf w},{\bf z})  )
    e^{-\varepsilon \| {\bf w}\|^2} 
    e^{-2i\varepsilon \langle {\bf w},{\bf z}\rangle}  \, d{\bf w}\, d{\bf z},
\]
where $\overline f({\bf w},{\bf z}) = \mathbb{E}\left[ f({\bf w},{\bf X}, {\bf z})  \right]  $
and ${\bf B}({\bf w},{\bf z})$ is a matrix valued function 
with ${\bf B}({\bf w},{\bf 0}) = \overline{\bf B}({\bf w})$.
This expression is the main tool that we will use to study asymptotically the average minimax regret.

%This leads to our integral representation of the Shtarkov sum
%\begin{equation}
%\label{eq-shtarkov-integral}
%S_\varepsilon(\xx^T)=
%(2\pi)^{-d} \int_{{\mathbb{R}}^d}
%\int_{{\mathbb{R}}^d} \prod_{t=1}^T  f(\ww,\xx_t,{\bf z}) \,
%e^{-\varepsilon \|\ww\|^2  -2 i\varepsilon \langle \ww,{\bf z} \rangle }
%\det\left( \nabla^2 L_\varepsilon(\cdot|\xx^T,\ww) \right)  \, d\ww
%    \, d{\bf z}.
%\end{equation}
%This is the main identity we use throughout to compute the regret and its asymptotic expansion.
%
%However, to estimate the average regret $\bar{r}_T^\eps$, so we need the average Shtarkov sum.
%We now assume that the vectors $\xx_1,\ldots,\xx_T$ are iid random vectors
%$\XX_1,\ldots, \XX_T$ that
%follow a probability distribution over bounded support. In what follows we assume that $\XX$ is %uniformly distributed in the unit ball. 
%\footnot{This assumption simplifies several of our computations. However, they can be directly extended %to rotation invariant distributions
%with a sufficiently fast decreasing tail, for example as $O(e^{- c\|{\bf x}\|})$ for some 
%constant $c> 0$.}
%Furthermore since $P$ and $\nabla^2 L_\varepsilon$ are bounded  in a bounded domain we find
%\begin{equation}
%\label{eq-average-S}
%{\mathbb{E}} S_\varepsilon(\XX^T) 
%=  (2\pi)^{-d} \int_{{\mathbb{R}}^d}
%\int_{{\mathbb{R}}^d}  {\mathbb{E}} \left[ \prod_{t=1}^T  f(\ww,\XX_t,{\bf z}) \,
%\det\left( \nabla^2 L_\varepsilon(y^T|\XX^T,\ww) \right) \right]
%e^{-\varepsilon \|\ww\|^2  -2 i\varepsilon \langle \ww,{\bf z} \rangle } \, d\ww \, d{\bf z}.
%\end{equation}

\subsection{Roadmap to the Proof of Proposition~\ref{theomain1}}

In order to keep the presentation as simple as possible we discuss
here only the case $d=1$ and concentrate on functions 
$p(w)$ satisfying (H). We also refer to \cite{djws24a} for several technical 
computations. However, as we mention before we generalize the results of \cite{djws24a}
significantly (we cover not only the range $\eps = \Omega( 1/\sqrt{T})$ but
the range $\eps = \Omega (\log T)^9/T^2$), including  the probit case ($p(w) = \Phi(w)$)
that needs even more technical refinements and is discussed
in the Appendix~\ref{app-probit}.

\subsubsection{Convergence issues of the Fourier integral}

We want to emphasize that the method described above has some convergence 
issues. The integral in (\ref{eq-shtarkov-integral}) has to be interpreted as
an iterated integral. It is not an absolutely convergent double integral 
on ${\mathbb R}\times {\mathbb R}$. This comes from the direct use of 
the integral formula for the inverse Fourier transform. Nevertheless, by
taking expectation with respect to $X^T$ we find the integral representation
(\ref{eq-average-S}) that turns out to be an absolutely convergent 
integral on ${\mathbb R}\times {\mathbb R}$ -- this is actually a kind of
miracle. 

In order to transfer the asymptotics from $\mathbb{E}[S_\varepsilon(X^T)]$
to $\mathbb{E}[\log(S_\varepsilon(X^T))]$ we need the corresponding asymptotic
expansion for the second moment $\mathbb{E}[S_\varepsilon(X^T)^2]$
(compare with the comments following Proposition~\ref{theomain1}).
We can proceed formally very similarly to obtain an integral representation
for $\mathbb{E}[S_\varepsilon(X^T)^2]$, however, at this stage this {\it miracle}
does not happen.
%As already worked out in \cite{djws24a} 
As discussed in Appendix~\ref{app-second} we need another
regularizing parameter to cover this case.
%(We will comment on this
%issue below).

\subsubsection{Gaussian approximation}

The integral (\ref{eq-average-S}) contains the factor $\overline f^{T-1}$. 
It is therefore natural to consider a local expansion for $\overline f$ and 
apply a Laplace-like approximation in order to evaluate the integral
(\ref{eq-average-S}) asymptotically. Actually we have 
\[
\overline f(w,z)= e^{-\frac 12 z^2 \overline B(w)} \left(  1  +
O\left( z^3 \min (1, |w|^{-4}) \right) + O\left( z^4 \min (1, |w|^{-6}) \right) \right)
\]
with $\overline B(w)$ from (\ref{eqBw-2}). Furthermore we have the property
$
\overline B(w) = \Theta\left( \min (1, |w|^{-3}) \right).
$
For example, if we restrict ourselves to the range
\begin{equation}
    \label{eq-range}
\mathcal{R} = \{(w,z)\in \mathbb{R}\times \mathbb{R} : |z| \le \max(1,|w|)^{3/2} T^{-1/2} (\log T)^{1/2} \}
\end{equation}
then we directly obtain
\begin{align}
\frac{T}{2\pi}\iint_R  
    &\overline f(w,z)^{T-1} B(w,z)  e^{-\varepsilon w^2} e^{-2i\varepsilon w  z}  \, dw\, dz \nonumber \\
    & \sim
    \frac{T}{2\pi}\int_{-\infty}^\infty  \overline B(w,0)  e^{-\varepsilon w^2}
    \int\limits_{ |z| \le \max(1,|w|)^{3/2} T^{-1/2} (\log T)^{1/2} }  
     e^{-\frac {T-1}2 \overline B(w) z^2}   \, dz\, dw 
    \label{eqintR} \\    
    &\sim 
    \frac {\sqrt T}{\sqrt{2\pi}}  \int_{-\infty}^\infty {\overline B(w)}^{1/2}
e^{-\varepsilon w^2 } \, dw.   \nonumber
\end{align}
This is exactly the asymptotic leading term (from Proposition~\ref{theomain1}).
However, it is  non-trivial task to show that the remaining parts of the integral  (\ref{eq-average-S}) outside the range $\mathcal{R}$ of (\ref{eq-range}) are negligible.

\subsubsection{Asymptotic properties for $\overline f(z,w)$ and $B(w,z)$}

The following lemmas collect some asymptotic properties 
for $\overline f(z,w)$ and $B(w,z)$ under hypothesis (H). 
They will be used to upper bound the
tails in the integral representation  (\ref{eq-shtarkov-integral}).
Most of the properties have been already stated in \cite{djws24a} but
only for the logistic case.  Proofs of  Lemma~\ref{Le7.1-2}--\ref{Le7.0-4} can be found in Appendix~\ref{app-proofs}.

\begin{lemma}\label{Le7.1-2}
For $|w|\le 1$ we uniformly have
\[
|\overline f(z,w)| \le \min \left( 1, \frac C{|z|} \right)
\]
for some constant $C > 0$.
Furthermore, 
for $|w|\ge 1$ we have
\[
|\overline f(z,w)| \le \min \left( 1, \frac {C_1}{\sqrt{|wz|}} + 
\frac {C_2 e^{|w|} } {|wz|} \right).
%\vspace{-0.4cm}
\]
\end{lemma}

\begin{lemma}\label{Le7.2-2}
Suppose that $c_1> 0$ is a given constant. Then there exists $c_2> 0$
such that
$$
\left|\overline f(z,w) \right| \le 1 - \frac {c_2 \max\left\{ 1, \log(|z|/|w|)\right)\}} {|w|}
$$
uniformly for $|z|\ge c_1 |w|$.
\end{lemma}

\begin{lemma}\label{Le7.2-4}
Suppose that $c_1> 0$ is a given constant. Then 
$\overline f(z,w)$ is given by,
\begin{equation}\label{eqLe7.2-4.1}
\overline f(z,w) = 1 - \frac{k(z/w)}{w} + O\left( \frac zw e^{- w} \right)    
\end{equation}
uniformly for $|w|\ge 1$ and $|z|/|w| \ge c_1$, where the function $k(v)$ is given by
\[
k(v) = \int_{-\infty}^\infty p(u)
\left( 1 - \exp\left( i \frac{p'(u)}{p(u)} u  v    \right) \right) du
\]
that satisfies
\[
k(v) = \frac 1\gamma\log |v| + \frac{\delta}{\gamma}\log\log |v| + O(1) 
\quad\mbox{and}\quad
k'(v) = \frac{1}{\sqrt |v|}\sum_{j=1}^J c_j \exp(i d_j v) + O(|v|^{-1})
\]
as $v\in \mathbb{R}$, $|v|\to \infty$,  where $c_j$ are some constants and $d_j$, $1\le j\le J$, are given by $d_j = u_j p'(u_j)/p(u_j)$, where $u_j$ are the zeros
of the function $((\log p(u))'u)'$. 

Furthermore we have 
\[
\frac{\partial}{\partial z} \overline f(z,w)  = 
\frac{1}{|w|^{3/2}\sqrt {|z|}} \sum_{j=1}^J c_j' \exp(i d_j z/w) +
O\left(  \frac{1}{|zw|}\right)
\]
for some constants $c_j'$.
\end{lemma}

\begin{lemma}\label{Le7.0-4}
We uniformly have
\[
|B(z,w)| = O\left( \min (1, |w|^{-3}) \right), \quad 
\overline B(w) = \Theta\left( \min (1, |w|^{-3}) \right)
\]
and
\[
B(z,w) = \overline B(w) + O( z^2 \min (1, |w|^{-5}) ).
\]
More precisely
\[
\overline B(w) = \frac{p'(0)^2}{3 p(0)^2}  + O(w^2) \qquad (w\to 0)
\]
and 
\[
\overline B(w) = \frac{1}{2|w|^3} \int_{-\infty}^\infty \frac{v^2p'(v)^2}{p(v)(1-p(v))}
\, dv + O(w^{-4}) \qquad (w\to \infty).
\]
Furthermore, 
\begin{align*}
\overline f(w,z) &= 1 - \Theta \left( z^2  \min (1, |w|^{-3}) \right) \qquad (\mbox{for $|z|\le
\max(1,c_1|w|)$})  \\
&= 1- \frac{z^2}2 \overline B(w) + O\left( z^3 \min (1, |w|^{-4}) \right) \\
&= e^{-\frac 12 z^2 \overline B(w)} \left(  1  +
O\left( z^3 \min (1, |w|^{-4}) \right) + O\left( z^4 \min (1, |w|^{-6}) \right) \right).
\end{align*}
for some constant $c_1>0$.
Finally, 
    suppose that $|z|\ge c_1 |w|$ for some $c_1> 0$. Then we have uniformly
    \[
    \frac{\partial}{\partial z} B(w,z) = 
    \frac{1}{|w|^{7/2}\sqrt{|z|}} \sum_{j=1}^J c_j'' 
    \exp\left( i d_j \frac{z}{w}  \right) +    
    O \left( \frac{1}{w^3 z} \right)
    \]
    for some constants $c_j''$.
\end{lemma}

\subsubsection{Some key estimates}\label{sec:keyestimates}

We recall that $\mathbb{E}[S_\varepsilon(X^T)  ]$ can be 
represented as $T\, J_0 + 2 \eps\ J_1$, $J_0$ and $J_1$ are
double integrals that look very similar (see (\ref{eq-average-S})).
We have already seen that the range 
$|z| \le \max(1,|w|)^{3/2} T^{-1/2} (\log T)^{1/2}$ in the double integral $J_0$ provides the (proposed) asymptotic leading term for
$\mathbb{E}[S_\varepsilon(X^T) ]$. The main issue is to provide
proper upper bounds for the {\it tails}. More precisely, we split up
the integrals in  (\ref{eq-average-S}) into three parts 
(for the sake of brevity, we only deal with $J_0$), where 
we focus on the second and third part, where we have to use
the upper bounds for $B(w,z)$ and $\overline f(w,z)$ in a 
proper way:

A: {\it The case $|w|\le 1$}. Here we proceed as in \cite{djws24a}.

B: {\it The case $1\le |w|\le \eta T$ where $\eta = \eta(T) = c_6 (\log T)^{-3}\to 0$
and $c_6$ is sufficiently large}. The range $|z|\le c_1 |w|$ can be again handled
as in \cite{djws24a}. So we do not repeat that. However, if 
$|z|\ge c_1 |w|$ we argue in a more precise way (in order to cover also the
range $\eps = \Omega( (\log T)^9/T^2)$ and not only the range $\eps = \Omega(1/\sqrt T)$).

First suppose that $c_1|w|\le z \le e^{2w^2}$. 
Here we use the formula 
(that follows from partial integration)
\begin{align}\label{eqintH}
\int_I H(z) e^{-2i\varepsilon zw} dz &= O\left( \frac{1}{\varepsilon w} 
\left( \max_{z\in I} |H(z)| + \left|\int_I H'(z) e^{-2i\varepsilon zw}\, dz \right|  \right) \right) \\
&= O\left( \frac{1}{\varepsilon w} 
\left( \max_{z\in I} |H(z)| + \int_I | H'(z)|\, dz   \right) \right) \nonumber
\end{align}
for the function 
\[
H(z) = B(w,z) \overline f(w,z)^{T-1}
\]
and the interval $I = [c_1 |w|,e^{2w^2}]$. 
By Lemma~\ref{Le7.0-4} and Lemma~\ref{Le7.2-2}  we find
\[
\max_{z\in I} \left| B(w,z) \overline f(w,z)^{T-1} \right| 
= O\left( w^{-3} e^{-cT/w}  \right)
\]
for some constant $c> 0$. For the derivative we have the representation
\begin{align}
    H'(z) &= B_z\overline f^{T-1} + B (T-1) \overline f^{T-2} \overline f_z 
    \nonumber\\
    &=  \frac{1}{|w|^{7/2}\sqrt{|z|}} \sum_{j=1}^J c_j''  
    \exp\left( i d_j \frac{z}{w}  \right)  \overline f^{T-1}  + 
    B (T-1) \overline f^{T-2} \frac{1}{|w|^{3/2}\sqrt {|z|}} \sum_{j=1}^J c_j' 
    \exp\left( i d_j \frac zw\right) \nonumber \\
    &+ O\left( \frac{e^{-c'T \frac{{\log{(z/w)}}}{w}} }{w^3 z} \right)
    + O\left( \frac{T}{w^3} e^{-c'T \frac{{\log{(z/w)}}}{w}} \frac 1{zw} \right) 
    \label{eqHasymprep}\\
    &= O\left( \frac{e^{-c'T \frac{{\log{(z/w)}}}{w}} }{w^{7/2} \sqrt{z}} \right)
    + O\left( \frac{T}{w^{9/2} \sqrt{z}} e^{-c'T \frac{{\log{(z/w)}}}{w}}  \right)
    \nonumber
%    \\
%    |H'(z)| &\le |B_z| |\overline f|^{T-1} + |B| (T-1) |\overline f|^{T-2} |\overline f_z| \\
%    &= O\left( \frac{e^{-cT/w}}{w^3 z} \right)
%    + O\left( \frac{T}{w^3} e^{-c'T \frac{{\log{(z/w)}}}{w}} \frac 1{zw} \right)\\
\end{align}
for some constant $c'> 0$.  
Note that 
\[
e^{-c'T \frac{{\log{(z/w)}}}{w}} = s^{-a},
\]
where $a:= c'T/w \ge c'/\eta = \Omega((\log T)^3) \to \infty$ as $T\to \infty$.
Thus, we directly obtain with the help of the substitution $s = z/w$ 
(where we now suppose that $w> 0$) the upper bound
\begin{align*}
    \int_{c_1w}^{e^{2w^2}} \frac{e^{-c'T \frac{{\log{(z/w)}}}{w}} }{w^{7/2} \sqrt{z}} 
    dz &= 
    \frac{1}{w^3} \int_{c_1}^{e^{2w^2}/w} s^{-a-\frac 12} \, ds  = O\left( \frac{T}{w^2} e^{-c'' T/w}    \right)
\end{align*}
for some $c''> 0$ and similarly 
\begin{align*}
    \int_{c_1w}^{e^{2w^2}} \frac{T}{w^{9/2} \sqrt{z}} e^{-c'T \frac{{\log{(z/w)}}}{w}}      dz &= 
    \frac{T}{w^4} \int_{c_1}^{e^{2w^2}/w} s^{-a-\frac 12} \, ds  = O\left( \frac{T^2}{w^3} e^{-c'' T/w}    \right).
\end{align*}
This gives 
\[
\int_{c_1w}^{e^{2w^2}} B(w,z) \overline f(w,z)^{T-1} e^{-2i\eps wz} \, dz
= O\left( \frac{T^2}{\eps w^2}  e^{-c'' T/w} \right) 
= O\left(   e^{-c''' T/w} \right) 
\]
for some constant $c'''> 0$.
Thus, we obtain
\begin{align*}
 J_{21} &= \frac {1}{2\pi} \int_{1\le |w|\le \eta T} \int_{c_1 |w|}^{e^{2w^2}} 
  B(w,z)  \overline f(w,{ z})^{T-1}
e^{-\varepsilon w^2 - 2 i\varepsilon  wz}
 \, dz   \, d{w}   \\
 &= O\left( \int_1^{\eta T}  {e^{-c'''T/w - \varepsilon w^2}} \, {dw}    \right) \\
 &= O\left( \int_1^{(T/\varepsilon)^{1/3}}  {e^{-c''' T^{2/3}\varepsilon^{1/3}}}  {dw} 
 + \int_{(T/\varepsilon)^{1/3}}^{\eta T}  e^{-\varepsilon w^2} \,dw  \right) \\
 &= O\left(  {e^{-(c/2) T^{2/3}\varepsilon^{1/3}}} \right) = O\left( \frac 1T \right)
\end{align*}
as long as $\varepsilon \ge c'''' T^{-2} (\log T)^9$ for a proper constant $c'''' > 0$.

In the range $|z|\ge e^{2w^2}$ we use the upper bound
$|\overline f(z,w)| \le C_2 \exp({e^{|w|}})/z$
and find
\[
\int_{e^{2w^2}}^\infty \left| B(w,z) \overline f(w,z)^{T-1}   \right|\, dz
= O\left( \frac{w^{-3}}{T} e^{(T-1)w^2 - 2(T-2) w^2  }      \right)
= O\left( \frac 1T e^{-T w^2/2}  \right) 
\]
and consequently 
\[
J_{22} = \frac {1}{2\pi} \int_{1\le |w|\le \eta T} \int_{ |z| \ge e^{2w^2}} 
  B(w,z)  \overline f(w,{ z})^{T-1}
e^{-\varepsilon w^2 - 2 i\varepsilon  wz}
 \, dz   \, d{w} =  O\left( \frac 1T \right).
\]
We note that it was essential to use inequality (\ref{eqintH}).
If we had upper bounded the corresponding integral by
$\int_I |H(z)|\, dz$ it would have been impossible to cover the
range $\eps = \Omega((\log T)^9/T^2)$. The same comment applies 
for the third range C.

C: {\it The case $|w|\ge \eta T$}.
We partition the integration with respect to $z$ into three ranges:
$|z|\le c_1 |w|$, $c_1|w| \le |z| \le e^{2 w^2}$, and $|z|\ge e^{2 w^2}$.

In the first case we use the trivial estimate $B \overline f^{T-1} = O(w^{-3})$
and obtain
\begin{align*}
    J_{31} &=  \frac {1}{2\pi} \int_{|w|\ge \eta T} \int_{ |z|\le c_1 |w|} 
  B(w,z)  \overline f(w,{ z})^{T-1}
e^{-\varepsilon w^2 - 2 i\varepsilon  wz}
 \, dz   \, d{w} \\
&= O\left( \int_{\eta T}^\infty w^{-2} e^{-\varepsilon w^2} \, dw    \right) = O\left(  \frac{1}{\eta^3 T^3} e^{-\eps \eta^2 T^2}   \right) = 
O\left( e^{-c (\log T)^3}\right).
\end{align*}

For the third range $|z|\ge e^{2w^2}$ we use the upper bound
$|\overline f(w,z)| \le C_2 e^{e^{|w|}}/|z|$ and the resulting bound
\[
\int_{e^{2w^2}}^\infty \left| B(w,z) \overline f(w,z)^{T-1}   \right|\, dz
= O\left( \frac 1T e^{-2T w^2}  \right) 
\]
to obtain
\begin{align*}
 J_{33} &=  \frac {1}{2\pi} \int_{|w|\ge \eta T} \int_{ |z|\ge e^{2w^2}} 
  B(w,z)  \overline f(w,{ z})^{T-1}
e^{-\varepsilon w^2 - 2 i\varepsilon  wz}
 \, dz   \, d{w} \\
&= O\left( \int_{\eta T}^\infty  \frac 1T  e^{-Tw^2}
e^{-\varepsilon w^2} \, dw \right) 
= O\left( e^{-\eta^3 T^3}\right)
\end{align*}
which is certainly negligible.

For the final case, $c_1|w| \le |z| \le e^{2 w^2}$,  
we set $H(z) = B(w,z) \overline f(w,z)^{T-1}$ which derivative is 
asymptotically represented by (\ref{eqHasymprep}). 
The error term part in (\ref{eqHasymprep}) can be easily handled with the estimate 
the second line of (\ref{eqintH}) and leads to an upper bound 
of the form 
\[
O\left( \frac{1}{\eps w} e^{-cT/w}  \right)
\]
(recall that we assume that $w> 0$). The same kind of upper bound
appears for the term $\frac 1{\eps w}\max |H(z)|$.
Next let us consider an integral of the form
\[
K = \int_{c_1w}^{e^{2w^2}} \frac{c_j''}{w^{7/2} \sqrt z} 
\exp\left(i d_j \frac zw  \right) \overline f^{T-1} e^{-2i\eps wz} \, dz,
\]
that is, one of the terms in the integral $\int_I H'(z) e^{-2i\eps wz}\, dz$.
We will use another partial integration step. For this purpose we note
that $\eps w^2 = \Omega((\log T)^3)$ which implies
$2\eps w  - d_j/w > \eps w$. Furthermore, the following derivative can
be upper bounded by
\begin{align*}
    \left( \frac{\overline f^{T-1}}{\sqrt z} \right)_z 
    = (T-1) \frac{\overline f^{T-2}}{\sqrt z} \overline f_z -  
    \frac{\overline f^{T-1}}{2 z^{3/2}}  
    = O\left( e^{-cT/w} \left( \frac{T}{w^{3/2} z} + \frac{1}{z^{3/2}}  \right) \right)
\end{align*}
Consequently we obtain the upper bound
\begin{align*}
    K & = O\left( \frac{e^{-cT/w}}{|2\eps w - d_j/w| w^4  }  
    + \frac{e^{-cT/w}}{|2\eps w - d_j/w| w^{7/2}  } 
    \int_{c_1|w|}^{e^{2w^2}} \left( \frac{T}{w^{3/2} z} + \frac{1}{z^{3/2}} \right) dz \right)\\
    &= O\left( \frac{e^{-cT/w}}{\eps w^5} 
    + \frac{e^{-cT/w}}{\eps w^{9/2}}  \left( \frac{Tw^2}{w^{3/2}} + \frac{1}{\sqrt w}  \right)  
    \right) = O\left(  \frac{T e^{-cT/w}}{\eps w^4}  \right)
\end{align*}
The other terms can be handled similarly which shows that
\[
\int_{c_1|w|}^{e^{2w^2}}  B(w,z) \overline f(w,z)^{T-1} e^{-2i\eps zw}\, dz
= O\left( \frac{1}{\eps |w|} e^{-cT/|w|}  \right).
\]
Thus, 
\begin{align*}
       J_{32} &=  \frac {1}{2\pi} \int_{|w|\ge \eta T} 
       \int_{  c_1 |w| \le |z|\le e^{2w^2}} 
  B(w,z)  \overline f(w,{ z})^{T-1}
e^{-\varepsilon w^2 - 2 i\varepsilon  wz}
 \, dz   \, d{w} \\
&= O\left( \int_{\eta T}^\infty \frac{1}{\eps |w|} e^{-cT/|w|} 
e^{-\varepsilon w^2} \, dw \right) 
= O\left( \frac{1}{\eps \eta T} e^{-\eps \eta^2 T^2}  \right)
= O\left( e^{-c (\log T)^3}\right).
\end{align*}

\subsubsection{The case of $d>1$}

In principle, the case $d>1$ can be handled very similarly to the case $d=1$.
For example, there is the same kind of Gaussian approximation 
\begin{align*}
&\overline f(\bw,\bz) = \exp \left(- \frac 12 \bz^\tau \overline B(\bw) \bz \right) \times
%\\
%& \quad \times
\left\{
\begin{array}{ll}
 (1 + O( \| \bz \|^3 +  \| \bz \|^4 ) )    &  \mbox{for $\|\bw \| \le 1$,} \\
\left( 1 + O\left( 
\frac{  \| \bz \|^3 }{  \| \bw \|^4} 
+\frac{   \| \bz \|^2 |\sin \varphi|^2 }{  \| \bw \|} 
\right) \right)
     &  \mbox{for $\|\bw \| > 1$.}
\end{array}
\right.
\end{align*}
that leads to the asymptotic leading term for $\E[S_\eps({\bf X}^T)]$.

However, most parts of the $2d$-dimensional integral do not contribute
to the asymptotic leading term and have to be upper bounded.
For example, instead of Lemma~\ref{Le7.1-2} we have an upper bound of the form
(compare with \cite{djws24a})
\begin{equation}\label{eqLe9.3.1}
|\overline f({\bf z},{\bf w})| \le \min \left( 1 , C_1\frac { \log (\| {\bf z} \|)   }{\| {\bf z} \| } \right)
\end{equation}
if $\|{\bf w}\| \le 1$ (for some constant $C_1> 0$)
and 
\begin{equation}\label{eqLe9.3.2}
|\overline f({\bf z},{\bf w})| \le \min \left( 1 , C_2 \frac { \log (\| {\bf z} \|\, \| {\bf w} \|)  + e^{\, \| {\bf w} \|}  }
{\sqrt{\| {\bf z} \|\, \| {\bf w} \| } }  \right).
\end{equation}
if  $\|{\bf w}\| \ge 1$ (for some constant $C_2 > 0$).

We do not repeat the technical details but refer (again) to \cite{djws24a},
where the $d$-dimensional case was worked out for the logistic
case $p(w) = (1+e^{-w})^{-1}$.

\subsection{Proof of Proposition~\ref{lem1-0}}

We recall the notation $\mathcal{B}_d$ for a  $d$-dimensional unit ball.
The $d$-dimensional volume $v_d$ of $\mathcal{B}_d$ is given by
\[
v_d = \frac{\pi^{d/2}}{\Gamma\left( \frac d2 +1 \right)}.
\]
We also note that $\S_d$ denotes the corresponding sphere that
has ($(d-1)$-dimensional) surface measure 
$s_d = d\, v_d = {2 \pi^{d/2}}/{\Gamma\left( \frac d2\right)}$.

We now provide the spectral decomposition of $\bbB(\bw)$.
\begin{lemma}
\label{lem1}
{\rm (i)}
Suppose that $d\ge 2$ and let
$\bu=\bw/||\bw||$ and set 
\[
q(w) = \frac{p'(w)^2}{p(w)p(-w)}. %= \frac{e^{x^2}}{2\pi \Phi(x) \Phi(-x)}.
\]
Then we have the following expression
$$
\bbB(\bw)=\phi(\bw)(\bI_d-\bu\otimes\bu)+\lambda(\bw)\bu\otimes\bu
$$
where {$\bI_d$ is the identity operator on $\mathbb{R}^d$ (thus $\bI_d-\bu\otimes\bu$
is the identity operator on the hyperplane orthogonal to $\bu$)} with
\begin{equation}
\label{eq-ball2}
    \lambda(\bw)=\frac{v_{d-1}}{v_d} \int_0^\pi 
\cos(\theta)^2\sin(\theta)^{d}q(\cos(\theta)\|\bw\|)d\theta 
\end{equation}
and
\begin{equation}
\label{eq-ball3}
    \phi(\bw)=  \frac{v_{d-1}}{v_d} \frac{1}{d+1}  \int_0^\pi
{\sin(\theta)^{d+2}} q(\cos(\theta)\|\bw\|)d\theta
\end{equation}
are the eigenvalues of $\bbB(w)$ with multiplicity $1$ and $d-1$.
\med
{\rm (ii)} The eigenvalue $\lambda(\bw)$ is asymptotically
$$
\lambda(\bw) =  \frac{2v_{d-1} }{v_d}q^*(3)  \|\bw\|^{-3} 
\left( 1 + O(  \|\bw\|^{-2}  ) \right),
$$
where $q^*(s)$ denotes the Mellin transform of $q(x)$.
Furthermore, the eigenvalue $\phi(\bw)$ is asymptotically
\[
\phi(\bw) = \frac{2v_{d-1}}{v_d(d+1)} \frac{ q^*(1)}{ \|\bw\| }  \left( 1 + O(  \|\bw\|^{-2}  ) \right).
\]
Consequently
$$
\det \bbB(\bw)=\lambda(\bw) \phi^{d-1}(\bw)  
=  \left(\frac{2v_{d-1}}{v_d}\right)^d \frac{1}{(d+1)^{d-1}}q^*(1)^{d-1} q^*(3) \|\bw\| ^{-d-2}
 \left( 1 + O(  \|\bw\|^{-2}  ) \right). 
$$
\end{lemma}

The proof of the spectral decomposition is completely the same as in 
\cite{djws24a}. Only the proof of the asymptotics for $\lambda(\bw)$ and
$\phi(\bw)$ needs a small modification. Since 
$\lambda(\bw)$ and $\phi(\bw)$ depend only on the absolute value
$w= \| \bw \|$ we also use the short hand notation $\lambda(w)$ and $\phi(w)$.

We now apply the machinery of analytic combinatorics, especially the Mellin transform asymptotics which can be learned from \cite{fs-book} and \cite{spa-book}. As in \cite{djws24a} one uses the Mellin transforms
$\lambda^*(s)$ and $\phi^*(s)$ of
$\lambda(w)$ and $\phi(w)$:
    $$
    \lambda^*(s)=\int_0^\infty\lambda(w)w^{s-1}dw , \ \ \ \ \ 
    \phi^*(s)=\int_0^\infty\phi(w)w^{s-1}  dw.
    $$
As in \cite{djws24a} it follows that
\begin{eqnarray*}
    \lambda^*(s)&=&\frac{2v_{d-1}}{v_d}
\int_0^1  (1-y^2)^{(d-1)/2}y^2 \int_0^\infty  q(yw)w^{s-1} dy\,  dw \\
    &=&\frac{2v_{d-1}}{v_d}q^*(s)
\int_0^1  (1-y^2)^{(d-1)/2}y^{2-s} dy \\
&=& \frac{2v_{d-1}}{v_d} q^*(s)  \beta_1^*(3-s)
\end{eqnarray*}
where 
\[
q^*(s) =  \int_0^\infty q(w)w^{s-1}dw 
\]
is the Mellin transform of $q(w)$ and
\[
\beta_1^*(s) = 
\frac{\Gamma\left( \frac{d+1}{2} \right)\Gamma\left( \frac{s}{2} \right)}
{2 \Gamma\left( \frac{d+1+s}{2} \right)}
\]
is the Mellin transform of the function
$(1-y^2)^{(d-1)/2}$ defined over $[0,1]$. As usual  
$\Gamma(s)$ denotes the Euler gamma function.
Note that $q^*(s)$ and $\beta_1^*(s)$ are analytic for $\Re(s)> 0$. 
Thus, the dominating singularity of
$\lambda^*(s)$ is a simple pole at $s=3$ (coming from $\Gamma\left( \frac{3-s}{2} \right)$)
with residue 
\[
{\rm res}(\lambda^*,s=3) = -\frac{2v_{d-1}}{v_d} q^*(3)
\]
This implies that 
\[
\lambda (\bw) = \lambda(\| \bw \|) = \frac{2v_{d-1}}{v_d} q^*(3) \| \bw \|^{-3} 
(1+ O(\| \bw \|^{-2})).
\]
as $w\to \infty$, since $s=5$ is the next pole of $\lambda^*(s)$.

We can make a similar analysis for $\phi^*(s)$ and we arrive at
    \begin{align*}
    \phi^*(s)&=\frac{2v_{d-1}}{v_d(d+1)} q^*(s) \beta_2(1-s),
    \end{align*}
where  
$\beta_2^*(s)$ is
the Mellin transform of the function 
$(1-y^2)^{(d+1)/2}$. Hence,
\[
\phi^*(s)=\frac{v_{d-1}}{v_d(d+1)} q^*(s)
\frac{\Gamma\left( \frac{d+3}{2} \right)\Gamma\left( \frac{1-s}{2} \right)}
{ \Gamma\left( \frac{d+4-s}{2} \right)}.
\]
Here the dominating singularity is a simple pole at $s=1$ with residue
\[
{\rm res}(\phi^*,s=1) = \frac{-2v_{d-1}}{v_d(d+1)} q^*(1).
\] 
The next pole is $s=3$. Thus, we have
\[
\phi(\bw) = \phi(\| \bw \| ) = \frac{2v_{d-1}}{v_d(d+1)} \frac{q^*(1)}{\| \bw \|}(1 + O(\| \bw \|^{-2}))
\]
and consequently
\[
\det\, \bbB(\bw) = \lambda(\bw) \phi(\bw)^{d-1}
= \left( \frac{2v_{d-1}}{v_d} \right)^2 \frac{1}{(d+1)^{d-1}}q^*(1)^{d-1} q^*(3)
\| \bw \| ^{-d-2} \left( 1 + O(  \|\bw\|^{-2}  ) \right)
\]
as proposed.

\section*{AI Disclosure}

We used Claude (Anthropic), a large language model, to check the manuscript for mathematical, typographical, and consistency errors. All results, derivations, and proofs were developed by the authors, who verified every suggested correction independently and take full responsibility for the content of the paper.

\section*{Acknowledgment}

This work was supported by NSF Center for Science of Information (CSoI) Grant
CCF-0939370 and by NSF Grant CCF-2211423.

\bibliographystyle{plainnat}
\bibliography{ml}

\newpage

\appendix

% \noindent
% \section*{Appendix}

\section{Proofs of Lemma~\ref{Le7.1-2}--\ref{Le7.0-4} }\label{app-proofs}

The proofs of Lemma~\ref{Le7.1-2}--\ref{Le7.0-4} rely mainly on the
following two further properties (that can be found in \citet{Huxley}).
Actually Lemma~\ref{Le5.2-2} is used more frequently, 
Lemma~\ref{Le5.3-2} is only used when Lemma~\ref{Le5.2-2} does not apply.
\begin{lemma}\label{Le5.2-2}
Let $\beta_1,\beta_2$ be real numbers with $\beta_1 < \beta_2$. Assume that $h$ is 
continuously differentiable on $[\beta_1,\beta_2]$ and has a monotone nonvanishing 
derivative. Then for each continuous function $H$ we have
\begin{equation}\label{eqLe5.2}
\left| \int_{\beta_1}^{\beta_2 } H(x) e^{ih(x)}\, dx \right| 
\le 2 \frac{\max_{[\beta_1,\beta_2]} |H| + V_{\beta_1}^{\beta_2} (H)}{ \min_{[\beta_1,\beta_2]} |h'|  } ,
\end{equation}
where $V_{\beta_1}^{\beta} (H)$ denotes the total variation of $H$ on $[\beta_1,\beta_2]$.
\end{lemma}

\begin{lemma}\label{Le5.3-2}
Let $\beta_1,\beta_2$ be real numbers with $\beta_1 < \beta_2$. Assume that $h$ is 
twice continuously differentiable on $[\beta_1,\beta_2]$ such that the second derivative is non-zero. 
Then for each continuous function $H$ we have
\begin{equation}\label{eqLe5.3}
\left| \int_{\beta_1}^{\beta_2 } H(x) e^{ih(x)}\, dx \right| 
\le 8 \frac{\max_{[\beta_1,\beta_2]} |H| + V_{\beta_1}^{\beta_2} (H)}{ \min_{[\beta_1,\beta_2]} \sqrt{|h''|}  }.
\end{equation}
\end{lemma}

The {\bf proof of Lemma~\ref{Le7.1-2}} is actually the same as that 
given in \cite{djws24a}. Instead of explicit logistic functions
$p(w) = (1 + e^{-w})^{-1}$ we use the properties stated in (H).
More precisely we set 
\[
h(x) = xz \frac{p'(xw)}{p(xw)} 
\]
which gives
\[
h'(x) = z \left( u(\log p(u))' \right)'  \qquad \mbox{(with $u= xw$)}.
\]
If $((\log p(u))'u)'\ne 0$ then we apply Lemma~\ref{Le5.2-2} 
and if we are close to the zeros of the function $((\log p(u))'u)'$, where Lemma~\ref{Le5.2-2} does not apply, we use the property that $((\log p(u))'u)''\ne 0$ in a small neighborhood
of the zero so that Lemma~\ref{Le5.3-2} applies.

Lemma~\ref{Le7.2-2} is an extension of a corresponding property of \cite{djws24a},
where it was only proved that $|\overline f(w,z)| \le 1 - \frac {c_2}{|w|}$ 
for some constant $c_2 > 0$ if $|z|\ge c_1 |w|$. 
Suppose that $w> 0$. Then we first have
\[
\left| \int_0^1 p(-xw) e^{ih(x)}\, dx \right| = O\left( \frac 1{|z|} \right).
\]
And similarly to the proof of Lemma~\ref{Le5.2-2} we have 
\begin{align*}
\left| \int_0^1 p(xw) e^{ih(-x)}\, dx \right|
&=
\left| \left( \int_0^{1/w} + \int_{1/w}^{(|u_0|+\eta)/w} + \int_ {(|u_0|+\eta)/w}^{c/w} 
+ \int_{c/w}^{1} \right)  p(xw) e^{ih(-x)}\, dx     \right| \\
&\le 1- \frac{c}{w} + O\left( \frac 1{|z|} + \frac 1{ \sqrt{|zw|} } + 
\frac{e^c}{|z|  c} \right),
\end{align*}
where $c > |u_0|+\eta$. By setting $c = \max\{ 1, \log(|z|/|w|) \}$
we, thus, obtain
\[
\left|\overline f(z,w) \right| 
\le 1- \frac{\max\{ 1, \log(|z|/|w|) \}}{w} + 
 O\left( \frac {\max\{ 1, \log(|z|/|w|) \} }{|z|} + \frac 1{ \sqrt{|zw|} }  \right)
\]
Thus, if $|z|\ge c_1' w$ for a sufficiently large constant $c_1'$ we have
\[
\left|\overline f(z,w) \right|  \le 
1 -\frac{c_2 \max\{ 1, \log(|z|/|w|) \}}{w}
\]
for some constant $c_2> 0$. Finally the case 
$c_1 w \le |z| \le c_1' w$ follows as in \cite{djws24a}.

Lemma~\ref{Le7.2-4} is a more precise form of Lemma~\ref{Le7.2-2}
and relies first on the computation
\begin{align*}
    \overline f(w,z) 
    &= \frac 12\int_{-1}^1 
    \left( p(xw)e^{ixz\frac{p'(xw)}{p(xw)}} + p(-xw)e^{-ixz\frac{p'(-xw)}{p(-xw)}} \right)dx \\
    &= 1- \int_{-1}^1 p(xw)\left( 1 - e^{ixz\frac{p'(xw)}{p(xw)}} \right) dx \\
    &= 1 - \frac{k(z/w)}{w} + \int_{|x|\ge 1}
    p(xw)\left( 1 - e^{ixz\frac{p'(xw)}{p(xw)}} \right) dx.
\end{align*}
It remains to upper bound the remaining integral. This can be done with the
help of the tail estimates provided by hypothesis (H).
The asymptotics of $k(v) = \frac{1}{\gamma}\log |v| + \frac{\delta}{\gamma}\log\log |v| + O(1)$ 
is an easy exercise. For the derivative $k'(v)$ we use the integral representation
\[
k'(v) = -i \int_{-\infty}^\infty p'(u) ue^{iu \frac{p'(u)}{p(u)} v } du.
\]
The integral around the zeros $u_j$ of $\left( u \frac{p'(u)}{p(u)}\right)'
= (u (\log p(u))')'$ can be asymptotically determined by a standard stationary phase integral
and gives a contribution of the form $c_j/\sqrt{|v|} \exp(i d_j v) + O(1/v)$, where
$d_j = u_j \frac{p'(u_j)}{p(u_j)}$. 

In the remaining parts of the integral we either
use trivial upper bounds or Lemma~\ref{Le7.0-4} in order get another $O(1/v)$ term.

The representation for $\frac{\partial}{\partial z}\overline f(w,z)$ is obtained in
the same way as that for $k'(v)$.

Finally, Lemma~\ref{Le7.0-4} is a direct analogue of corresponding properties
from \cite{djws24a} for the logistic case. We only added an upper bound for
$\frac{\partial}{\partial z} B(w,z)$ that is immediate from the integral
representation of $B(w,z)$ and by a direct application of 
Lemma~\ref{Le5.2-2}.

\section{The second moment}\label{app-second}

The main difference to the first moment is that 
the second moment $\E[S_\eps(\bx^T)^2]$ cannot be explicitly represented as
a convergent multi-dimensional integral. In order to handle this
problem we use a 
regularized version of $S_\eps(\bx^T)$ of the form 
\begin{equation}\label{eqSepseta}
S_\eps^\nu(x^T) 
=
\frac 1{2\pi} \int_{{\mathbb{R}}}
\int_{{\mathbb{R}}} \prod_{t=1}^T  f(w,x_t,{z}) \,
e^{-\varepsilon w^2  -2 i\varepsilon wz }
\nabla^2 L_\varepsilon(y^T|x^T,w) e^{-\nu z^2}  \, dw
    \, d{z}
\end{equation}
which is absolutely convergent as a double integral if $\nu> 0$ and has the property that
\[
S_\eps(x^T) = \lim_{\nu \to 0} S_\eps^\nu(x^T). 
\]
As in \cite{djws24a} it follows that
\[
\left| S_\eps(x^T) -  S_\eps^\nu(x^T)  \right| 
= O\left( \left( \frac{\nu}{\eps^2} + \frac{\nu^{\frac 12}}{ \eps^{\frac 32} } \right) e^{O(T^2/\eps)}    \right)
\]
and consequently (since $\E[S_\eps(x^T)] = O(\sqrt T)$ )
\[
\left| \E[S_\eps(x^T)^2] -  \E[S_\eps^\nu(x^T)^2]   \right| 
= O\left( \left( \frac{\nu}{\eps^2} + \frac{\nu^{\frac 12}}{ \eps^{\frac 32} } \right) e^{O(T^2/\eps)}    \right).
\]
In particular, if we choose
\begin{equation}\label{eqetachoice}
\nu = e^{-C\, T^2/\eps} >0
\end{equation}
for a sufficiently large constant $C$ we find
\[
\left| \E[S_\eps(x^T)^2] -  \E[S_\eps^\nu(x^T)^2]   \right| 
= O\left( \eps^{-2} e^{-C' T^2/\eps } \right) = O \left( T  e^{-C' (\log T)^9} \right)
\]
if $\eps \gg (\log T)^9T^{-2}$. 

Thus, it suffices to compute $\E[S_\eps^\nu(x^T)^2]$. Since $\nu > 0$, we know that
$S_\eps^\nu(x^T)$ is represented as an absolute convergent double integral (\ref{eqSepseta}),
by dominated convergence we obtain
\begin{align*}
&\E[S_\eps^\nu(x^T)^2] =
\frac 1{(2\pi)^2} \int_{{\mathbb{R}^4}}
\E \left[  \prod_{t=1}^T  \left( f(w_1,x_t,{z_1}) \overline{f(w_2,x_t,{z_2})}  \right)
\nabla^2 L_\varepsilon(y^T|x^T,w_1) \nabla^2 L_\varepsilon(y^T|x^T,w_2)    \right] \\
&\qquad \qquad \times
e^{-\varepsilon (w_1^2+w_2^2)  -2 i\varepsilon (w_1z_1-w_2z_2) }
 e^{-\nu (z_1^2+z_2^2)}  
 \, dw_1\, dw_2\, d{z_1}\, dz_2 \\
&= \frac{T^2-T}{(2\pi)^2}  \int_{{\mathbb{R}^4}} 
\overline{\overline{f}}(w_1,w_2,z_1,z_2)^{T-1} 
B(z_1,w_1)B(z_2,w_2) 
e^{-\varepsilon (w_1^2+w_2^2)  -2 i\varepsilon (w_1z_1-w_2z_2) } e^{-\nu (z_1^2+z_2^2)}  
 \, dw_1\, dw_2\, d{z_1}\, dz_2 \\
 &+ \frac{T}{(2\pi)^2}  \int_{{\mathbb{R}^4}} 
\overline{\overline{f}}(w_1,w_2,z_1,z_2)^{T-1} 
B_2(z_1,z_2,w_1,w_2) 
e^{-\varepsilon (w_1^2+w_2^2)  -2 i\varepsilon (w_1z_1-w_2z_2) } e^{-\nu (z_1^2+z_2^2)}  
 \, dw_1\, dw_2\, d{z_1}\, dz_2 \\
& + 2 \frac {2\eps T}{(2\pi)^2}  \int_{{\mathbb{R}^4}} 
\overline{\overline{f}}(w_1,w_2,z_1,z_2)^{T-1} \overline f(w_1,z_1) B(z_2,w_2)
e^{-\varepsilon (w_1^2+w_2^2)  -2 i\varepsilon (w_1z_1-w_2z_2) } e^{-\nu (z_1^2+z_2^2)}  
 \, dw_1\, dw_2\, d{z_1}\, dz_2 \\
&+ \frac {(2\eps)^2}{(2\pi)^2}  \int_{{\mathbb{R}^4}} 
\overline{\overline{f}}(w_1,w_2,z_1,z_2)^{T} 
e^{-\varepsilon (w_1^2+w_2^2)  -2 i\varepsilon (w_1z_1-w_2z_2) } e^{-\nu (z_1^2+z_2^2)}  
 \, dw_1\, dw_2\, d{z_1}\, dz_2 \\
&= (T^2-T) \cdot \overline J_0^\nu + T \cdot \overline J_{0,2}^\nu +
2\eps T \cdot \overline J_1^\nu +  (2\eps)^2  \overline J_2^\nu,
\end{align*}
where 
\begin{align*}
 &\overline{\overline{f}}(w_1,w_2,z_1,z_2) 
= \mathbb{E} \left[ f(w_1,X,z_1) \overline{ f(w_2,X,z_2)}   \right]   \\
& = \frac 12  \int_{-1}^1
\left(  \frac {e^{ -ixz_1/(1+e^{xw_1}) } } { 1+e^{-xw_1} } + \frac {e^{ ix
z_1/(1+e^{-xw_1}) } } { 1+e^{xw_2} }
   \right) 
   \left(  \frac {e^{ ixz_2/(1+e^{xw_2}) } } { 1+e^{-xw_2} } + \frac {e^{ -ix
z_2/(1+e^{-xw_2}) } } { 1+e^{xw_2} }
   \right)\, dx
\end{align*}
and
\[
B_2(z_1,z_2,w_1,w_2) = 
\E \left[ f(w_1,X,z_1) \overline{ f(w_2,X,z_2)} p(X w_1)p(-Xw_1) p(Xw_2) p(-Xw_2) X^4  \right].
\]
By using corresponding upper bounds for $\overline{f}(w_1,w_2,z_1,z_2)$ 
(compare with \cite{djws24a}) one can handle the integrals
$J_0^\nu, \overline J_{0,2}^\nu,  \overline J_1^\nu,\overline J_2^\nu$.
As in the case of the expected value, it follows, for example, that
\[
\overline J_0^\nu = J_0^2(1 + O( T^{-\beta})) + O( (1-\kappa)^{T} \log \nu^{-1})
\]
for some $\beta > 0$ and for some $\kappa > 0$. Putting all these estimates 
together we finally obtain
(by setting $\nu = \exp( - C T^2/\eps)$, see (\ref{eqetachoice}))
\[
\E[S_\eps^\nu(x^T)^2] = \E[S_\eps(x^T)]^2(1 + O(T^{-\beta})) 
\]
and consequently
\begin{equation}
\label{eq-ES2AD}
\E[S_\eps(x^T)^2] = \E[S_\eps(x^T)]^2(1 + O(T^{-\beta})).
\end{equation}

\section{The probit class} \label{app-probit}

\medskip

%\begin{itemize}
%    \item Only probit case for $d=1$
%    \item Gaussian approximation maybe without proof
%    \item Some upper bounds for $\overline f$
%    \item Asymptotic formula for $\overline f$
%    \item Some key parts of the tail estimates.
%\end{itemize}

We assume that $d=1$ so that $X^T$ is iid and  uniformly distributed on $[-1,1]$. 
We also use as $p(w)$ the Gaussian distribution function (that is, the probit case)
\[
p(w) = \Phi(w) = \frac 1{\sqrt{2\pi}} \int_{-\infty}^w  e^{-v^2/2}\, dv.
\]
Note that $p(w)$ satisfies $1-p(w) = p(-w)$. 

Since $\Phi'(w) = \frac{1}{\sqrt{2\pi}} e^{-w^2/2}$ and
$\Phi(w) > 1 - {e^{-w^2/2}}/{(\sqrt{2\pi}\, w) } $ (for $w> 0$) and more precisely 
\[
\Phi(w) = 1 - \frac{e^{-w^2/2}}{\sqrt{2\pi}\, w } + \frac{e^{-w^2/2}}{\sqrt{2\pi}\, w^3 } 
\left( 1 + O\left( w^{-2} \right) \right)
\]
as $w\to + \infty$, $p(w) = \Phi(w)$ satisfies the properties
\[
(\log p(w))'' < 0 \quad\mbox{and}\quad (\log(1-p(w))'' < 0  
\]
and 
\begin{align*}
p'(w) &= O(1), \ p''(w) = O(1),\ p'''(w) = O(1),  \nonumber \\
(\log p)' &= O(w),\ (\log p)'' = O(w^2),\ (\log p)''' = O(w^3), \\ % \label{eqpcond2}\\
(\log(1-p))' &= O(w),\ (\log(1-p))'' = O(w^2),\ (\log(1-p))''' = O(w^3).    \nonumber
\end{align*}
It is also easy to check that the property 
\begin{equation} \label{eqG-1ap}
\limsup_{|a|\to \infty} \frac{|G_{y^T|x^T}^{-1}(a)|}{|a|} > 0   
\end{equation}
holds. Suppose that $y^T$ and $x^T$ are given
and without loss of generality assume that $w > 0$. Then we have
\[
G_{y^T|x^T}(w) = w \sum_{1\le t\le T,\, y_tx_t < 0} x_t^2 + 2\varepsilon w + O\left( \frac 1w \right).
\]
Thus, 
\[
a = G_{y^T|x^T}(w) = O(w)  
\]
which implies (\ref{eqG-1ap}).

With the help of these properties of $p(w) = \Phi(w)$ it follows that
the expected regularized Shtarkov sum is given by
\begin{align*}
\nonumber
{\mathbb{E}} [S_\varepsilon(X^T)] &=   \frac T{2\pi} \int_{-\infty}^\infty  \int_{-\infty}^\infty  \overline f(w,{ z})^{T-1}
B(w,z)  e^{-\varepsilon w^2 - 2 i\varepsilon  wz}
 \, dw   \, d{z}\\
&+ \frac {2\varepsilon} {2\pi} \int_{-\infty}^\infty   \int_{-\infty}^\infty
 \overline f(w,{ z})^{T}
e^{-\varepsilon w^2 - 2 i\varepsilon  wz}
 \, dw   \, d{z}  \\
&=: T \cdot J_0 + 2\varepsilon\cdot J_1,
\end{align*}
where
\begin{align}
\overline f(w,{z}) &= {\mathbb{E}}[  f (w,X,{ z}) ]   \label{eqfbarrepd1}\\
&= \frac 1{2} \int_{-1}^1 
\left(  \Phi(xw) \exp\left (-i \frac{e^{-x^2w^2/2}}{\sqrt{2\pi}\, \Phi(xw)}xz \right) 
+  \Phi(-xw) \exp\left (i \frac{e^{-x^2w^2/2}}{\sqrt{2\pi}\, \Phi(-xw)}xz \right) \right) 
\, dx,
\nonumber
\end{align}
and where $B(z,w)$ abbreviates
\begin{align*}
    B(w,z) &=  {\mathbb{E}}  \Bigg[ 
     \Phi(Xw) \exp\left (-i \frac{e^{-X^2w^2/2}}{\sqrt{2\pi}\,\Phi(Xw)}Xz \right) 
     \left( \frac{e^{-X^2w^2}}{2\pi \Phi(Xw)^2  }  + \frac{Xw e^{-X^2w^2/2}}{\sqrt{2\pi}\, \Phi(Xw)}  \right) X^2 \\
     &\qquad \qquad+
     \Phi(-Xw) \exp\left (i \frac{e^{-X^2w^2/2}}{\sqrt{2\pi}\,\Phi(-Xw)}Xz \right) 
     \left( \frac{e^{-X^2w^2}}{2\pi \Phi(-Xw)^2  }  - \frac{Xw e^{-X^2w^2/2}}{\sqrt{2\pi}\, \Phi(-Xw)}  \right) X^2
    \Biggr] \\
    &=  \frac 1{2} \int_{-1}^1 \Bigg( 
     \exp\left (-i \frac{e^{-x^2w^2/2}}{\sqrt{2\pi}\,\Phi(xw)}xz \right) 
     \left( \frac{e^{-x^2w^2}}{2\pi \Phi(xw)  }  + \frac{xw e^{-x^2w^2/2}}{\sqrt{2\pi}}  \right) x^2 \\
     &\qquad \qquad+
     \exp\left (i \frac{e^{-x^2w^2/2}}{\sqrt{2\pi}\,\Phi(-xw)}xz \right) 
     \left( \frac{e^{-x^2w^2}}{2\pi \Phi(-xw)  }  - \frac{xw e^{-x^2w^2/2}}{\sqrt{2\pi}}  \right) x^2
    \Biggr)\, dx.
\end{align*}
We also set 
\[
\overline B(w) = B(w,0) = 
{\mathbb{E}} \left[ \frac{X^2 e^{-X^2w^2}}{2\pi\, \Phi(Xw)\Phi(-Xw)} \right]
= \frac{1}{2}
\int_{-1}^1 \left( \frac{x^2 e^{-x^2w^2}}{2\pi \,\Phi(xw)\Phi(-xw)} \right)\, dx.
\]

Our goal is to give a full proof of the following asymptotic property that is the basis of all other results, see Theorem~\ref{th:main}
(we skip the corresponding computations for the second moment and for $d> 1$, they are more involved but follow precisely the lines given here combined with the methods from \cite{djws24a}):
\begin{proposition}\label{Pro2}
    Suppose that $p(w) = \Phi(w)$ and that $X^T$ are iid and uniformly distributed
on $[-1,1]$. Then we have
    uniformly for $\varepsilon \ge (\log T)^9/T^2$ 
    \[
{\mathbb{E}} [S_\varepsilon(X^T)] = 
\frac {\sqrt T}{\sqrt{2\pi}}  \int_{-\infty}^\infty {\overline B(w)}^{1/2}
e^{-\varepsilon w^2 } \, dw + O\left( T^{-\frac 12 - \beta} \right) 
\]
for some $\beta > 0$.
\end{proposition}

We start with some technical lemmas.
\begin{lemma}\label{Le7.0-3}
We uniformly have
\[
|B(z,w)| = O\left( \min (1, |w|^{-3}) \right), \quad 
\overline B(w) = \Theta\left( \min (1, |w|^{-3}) \right)
\]
and
\[
B(z,w) = \overline B(w) + O( |z| \min (1, |w|^{-4}) ).
\]
More precisely
\[
\overline B(w) = \frac 2{3\pi}  + O(w^2) \qquad (w\to 0)
\]
and
\[
\overline B(w) = \frac{1}{4\pi w^3} \int_{-\infty}^\infty \frac{v^2e^{-v^2}}{\Phi(v)\Phi(-v)}
\, dv + O(w^{-1}e^{-w^2/2}) \qquad (w\to \infty).
\]
Furthermore, 
\begin{align*}
\overline f(w,z) &= 1 - \Theta \left( z^2  \min (1, |w|^{-3}) \right) \qquad (\mbox{for $|z|\le
\max(1,c_1|w|)$})  \\
&= 1- \frac{z^2}2 \overline B(w) + O\left( z^3 \min (1, |w|^{-4}) \right) \\
&= e^{-\frac 12 z^2 \overline B(w)} \left(  1  +
O\left( z^3 \min (1, |w|^{-4}) \right) + O\left( z^4 \min (1, |w|^{-6}) \right) \right).
\end{align*}
for some constant $c_1>0$.
\end{lemma}

\begin{proof}
By symmetry we can rewrite the definition of $\overline f(w,{z})$:
\[
\overline f(w,{z}) = \int_{0}^1 
\left(  \Phi(xw) \exp\left (-i \frac{e^{-x^2w^2/2}}{\sqrt{2\pi}\, \Phi(xw)}xz \right) 
+  \Phi(-xw) \exp\left (i \frac{e^{-x^2w^2/2}}{\sqrt{2\pi}\, \Phi(-xw)}xz \right) \right)  \, dx,
\]
By differentiation we directly obtain
{\small
\begin{align*}
\overline f(w,0) &= \int_0^1 
\left( \Phi(xw) + \Phi(-xw)  \right) \, dx = \int_0^1 1\, dx = 1, \\
 \frac{\partial \overline f}{\partial z} (w,z) 
&=  \frac{-i}{\sqrt{2\pi}}\int_{0}^1 
x e^{-x^2w^2/2}\left(\exp\left (-i \frac{e^{-x^2w^2/2}}{\sqrt{2\pi}\, \Phi(xw)}xz \right) 
-\exp\left (i \frac{e^{-x^2w^2/2}}{\sqrt{2\pi}\, \Phi(-xw)}xz \right) \right)  \, dx, \\
\frac{\partial \overline f}{\partial z} (w,0) &=  \frac{-i}{\sqrt{2\pi}}\int_{0}^1 0\, dx = 0, \\ 
\frac{\partial^2 \overline f}{\partial z^2} (w,z) 
&= \frac{-1}{2\pi} \int_{0}^1 
x^2 e^{-x^2w^2}\left( \frac 1{\Phi(xw)} 
\exp\left (-i \frac{e^{-x^2w^2/2}}{\sqrt{2\pi}\, \Phi(xw)}xz \right) 
+ \frac 1{\Phi(-xw)} 
\exp\left (i \frac{e^{-x^2w^2/2}}{\sqrt{2\pi}\, \Phi(-xw)}xz \right) \right)  \, dx, \\
\frac{\partial^2 \overline f}{\partial z^2} (w,0) 
&= -\frac{1}{2\pi} \int_{0}^1 \frac{x^2 e^{-x^2w^2}}{\Phi(xw)\Phi(-xw)}\, dx 
= - \overline B(w), \\
\frac{\partial^3 \overline f}{\partial z^3} (w,z) 
&= \frac{i}{2\sqrt{2\pi^3}} \int_{0}^1
x^3 e^{-3x^2w^2/2}\Biggl( \frac 1{\Phi(xw)^2} 
\exp\left (-i \frac{e^{-x^2w^2/2}}{\sqrt{2\pi}\, \Phi(xw)}xz \right) \\
&- \frac 1{\Phi(-xw)^2} 
\exp\left (i \frac{e^{-x^2w^2/2}}{\sqrt{2\pi}\, \Phi(-xw)}xz \right) \Biggr)\, dx.
\end{align*}
}

Since $\Phi(xw)\Phi(-xw) = \Phi(0)^2 + O(w^2 x^2)$ and $e^{-x^2w^2} = 1 + O(x^2w^2)$ 
we have (as $w\to 0$)
\begin{align*}
\overline B(w) &= \int_{-1}^1  \frac{x^2}{4\pi\, \Phi(0)^2} \, dx 
+ O\left( \int_{-1}^1 w^2 x^4\, dx   \right) \\
&= \frac{2}{3\pi}   + O(w^2).
\end{align*}
For $w\to \infty$ we  obtain
\begin{align*}
\overline B(w) &= \frac 12 \int_{-1}^1  \frac{x^2e^{-x^2w^2}}{2\pi\, \Phi(xw)\Phi(-xw)}\, dx 
= \frac{1}{4 \pi w^3} \int_{-w}^w \frac{v^2 e^{-v^2}}{\Phi(v)\Phi(-v)}\, dv\\
&= \frac{1}{4 \pi w^3} \int_{-\infty}^\infty \frac{v^2 e^{-v^2}}{\Phi(v)\Phi(-v)}\, dv 
+ O\left( w^{-3} \int_w^\infty v^3 e^{-v^2/2}\, dv  \right) \\
&=\frac{1}{4 \pi w^3} \int_{-\infty}^\infty \frac{v^2 e^{-v^2}}{\Phi(v)\Phi(-v)}\, dv 
+ O\left( w^{-1}  e^{-w^2/2}  \right).
\end{align*}
Putting these two properties together we also get 
\[
\overline B(w) = \Theta\left( \min (1, |w|^{-3}) \right).
\]
Similarly it follows that $\frac{\partial^3 \overline f}{\partial z^3} (w,z) = O(1)$
as $w\to 0$ (uniformly in $z$) and that, as $w\to \infty$
\begin{align*}
    \frac{\partial^3 \overline f}{\partial z^3} (w,z) 
    &= O\left( \int_0^1 x^3 e^{-3x^2w^2/2}\left( \frac{1}{\Phi(xw)^2} + \frac{1}{\Phi(-xw)^2}    \right) \, dx \right) \\
    & = O \left(  \int_0^\infty x^3 (xw)^2 e^{-x^2w^2/2}   \right) = O(w^{-4}).
\end{align*}
Thus, it immediately follows 
that
\[
\overline f(z,w)= 1 - \frac {z^2}2 \overline B(w) + O\left( z^3 \min (1, |w|^{-4}) \right)
\]
and by expanding $\overline f(z,w) = e^{\log \overline f(z,w) }$ we obtain the third representation
for $\overline f(z,w)$ 
(where we use $z^2 \min (1, |w|^{-6})$ as the order of $z^2 \overline B(w)^2$).

Next, if $|z|\le \max(1,c_1|w|)$ (for some sufficiently small constant $c_1> 0$) it follows that
\[
z^2\overline B(w) \ge z^3 \min (1, |w|^{-4}).
\]
Thus we also get 
\[
\overline f(w,z) = 1 - \Theta \left( z^2  \min (1, |w|^{-3}) \right).
\]

Finally we consider $B(w,z)$. Clearly we have $B(w,z) = O(1)$ for $w\to 0$
(and uniformly in $z$). For $w\to \infty$ we argue similarly as above and obtain
\begin{align*}
    |B(w,z)| &\le 4 \int_0^\infty
    \left( \frac{e^{-x^2w^2}}{2\pi\, \Phi(-|xw|)} + \frac{x|w|e^{-x^2w^2/2}}{\sqrt{2\pi}}   \right)\, dx \\
    &= O\left( \int_0^\infty w x^3 e^{-x^2w^2/2}\, dx   \right) = O(w^{-3})
\end{align*}

Finally we use the expansion $e^{iu} = 1 + O(u)$
to obtain
\begin{align*}
   B(z,w) =  \overline B(w) +  O( |z| \min (1, |w|^{-4}) )
\end{align*}
which completes the proof of the lemma.
\end{proof}

\begin{lemma}\label{Le7.1-3}
There exists $w_0> 0$ with the following property.
For $|w|\le w_0$ we uniformly have
\[
|\overline f(z,w)| \le \min \left( 1, \frac C{|z|} \right)
\]
for some constant $C > 0$.
Furthermore, 
for $|w|\ge w_0$ we have
\[
|\overline f(z,w)| \le \min \left( 1, \frac {C_1}{\sqrt{|wz|}} + 
\frac {C_2 e^{|w|^2/2} } {|w^2z|} \right).
%\vspace{-0.4cm}
\]
for some constants $C_1, C_2 > 0$.
\end{lemma}

\begin{proof}
We consider the function
\[
h(x) = \frac{e^{-x^2w^2/2}}{\sqrt{2\pi}\, \Phi(xw)} xz
\]
that satisfies
\[
h'(x) = z \overline h (xw),
\] 
where $\overline h(u)$ is given by
\[
\overline h(u) = - \frac{u^2 e^{-u^2/2}}{\sqrt{2\pi}\, \Phi(u)}- \frac{ue^{-u^2}}{2\pi \Phi(u)^2} + 
\frac{e^{-u^2/2}}{\sqrt{2\pi}\, \Phi(u)}.
\]
We have the following three different asymptotic regimes:
\begin{align*}
    \overline h(u) &\sim - \frac{u^2 e^{-u^2/2}}{\sqrt{2\pi}} \qquad (u \to \infty), \\
    \overline h(u) &\sim \sqrt{\frac 2\pi} \qquad (u \to 0), \\
    \overline h(u) &\sim - 2u  \qquad (u \to - \infty).
\end{align*}
Furthermore there is a unique zero $u_0 > 0$ of $\overline h(u)$ 
that satisfies $\overline h'(u_0) < 0$.

Now, $\overline f(w,z)$ can be represented as
\[
\overline f(w,z) = \frac 12 \int_{-1}^1 \Phi(xw) e^{ i  h(x)}\, dx + 
\frac  12 \int_{-1}^1 \Phi(-xw) e^{ i  h(-x)} \, dx.
\]
Note that $\Phi(xw)$ and $\rho(x)$ are uniformly bounded and that 
the variation of $\Phi(xw)\rho(x)$ is uniformly bounded, too. 
Next we set $w_0 = u_0-\eta$ for a sufficiently small $\eta > 0$
such that $\overline h''(u) \ne 0$ on the interval $[u_0-\eta, u_0 + \eta]$.

If $|w|\le w_0$ then we have $|xw|\le u_0-\eta$ for  $|x|\le 1$ so that 
\[
|h'(x)| = |z| |\overline h(xw)| \ge C' |z|   \qquad (|x|\le 1)
\]
for some constant $C' > 0$. Hence, a direct application of
Lemma~\ref{Le5.2-2} implies
\[
| \overline f(w,z) | \le \frac{C}{|z|}
\]
for some constant $C> 0$.

Next, if $|w|\ge w_0$ then we cut out the interval
\[
I_0(w) := \left[ \frac{u_0-\kappa}{w}, \frac{u_0+\kappa}{w} \right]
\]
from the interval $[-1,1]$ if there is a non-empty intersection.
For $x \in I_0(w)$ (which is equivalent to $xw \in [u_0-\kappa,u_0+\kappa]$)
we have
\[
h''(x) = zw \overline h'(xw) 
\]
and consequently
\[
|h''(x)| \ge C'' |wz|   \qquad (x\in I_0(w))
\]
for some constant $C''> 0$. Hence by applying  Lemma~\ref{Le5.3-2} 
we obtain an upper bound for the corresponding
integral of the form $O(1/\sqrt{|wz|})$.

Finally in the remaining part of the interval $[-1,1]$ we certainly have $h'(x)\ne 0$
and 
\[
|h'(x)| \ge C''' |z| w^2 e^{-w^2/2}
\]
for some constant $C'''> 0$. Thus, we can apply again Lemma~\ref{Le5.2-2}
and obtain (for $|w|\ge w_0$)
\[
|\overline f(z,w)| \le \frac {C_1}{\sqrt{|wz|}} + 
\frac {C_2 e^{|w|^2/2} } {|w^2z|}
\]
for proper constants $C_1,C_2 > 0$.
Finally we note that we always have the trivial upper bound $|\overline f(z,w)|\le 1$.
\end{proof}

\begin{lemma}\label{Le7.2-3}
Suppose that $c_1> 0$ is a given constant. Then there exists $c_2> 0$
such that
$$
\left|\overline f(z,w) \right| \le 1 - \frac {c_2 \max\left\{ 1, \sqrt{\log(|z|/|w|)}\right)\}} {|w|}
$$
uniformly for $|z|\ge c_1 |w|$.
\end{lemma}

\begin{proof}
We consider first the case $|x|\ge c_1' |w|$, where $c_1'$ will be chosen sufficiently large.
Without loss of generality we assume that $w > 0$.
As in the proof of Lemma~\ref{Le7.0-3} it follows that
\[
\left| \int_0^1 \Phi(xw) e^{ih(-x)} \, dx \right| = O\left( \frac 1{|z|} \right)
\]
and that
\begin{align*}
\left| \int_0^1 \Phi(-xw) e^{ih(x)} \, dx \right|
&= 
\left| \left( \int_0^{(u_0-\eta)/w} + \int_{(u_0-\eta)/w}^{(u_0+\eta)/w} + \int_ {(u_0+\eta)/w}^{c/w} 
+ \int_{c/w}^1 \right)  \Phi(-xw) e^{ih(x)} \, dx     \right| \\
&\le 1- \frac{c}{w} + O\left( \frac 1{|z|} + \frac 1{ \sqrt{|zw|} } + 
\frac{e^{c^2/2}}{|z| c^2}\right),
\end{align*}
where $c > u_0+\eta$ (recall that $0<u_0 <1$ 
is the only zero of $\overline h(u)$).

By setting $c = \max\{ 1, 2 \sqrt{\log(|z|/|w|)} \}$
we, thus, obtain
\begin{align*}
\left|\overline f(w,z) \right| 
&\le 1- \frac{ \max\{ 1, \sqrt{2\log(|z|/|w|)} \}}{w} \\
&+ 
 O\left( \frac {\max\{ 1, \sqrt{\log(|z|/|w|)} \} }{|z|} + \frac 1{ \sqrt{|zw|} } 
 + 
 O\left( \frac{1}{w \log(|z|/|w|)}   \right) \right)
\end{align*}
Thus, if $|z|\ge c_1' w$ for a sufficiently large constant $c_1'$ we have
\[
\left|\overline f(z,w) \right|  \le 
1 -\frac{c_2 \max\{ 1, \sqrt{\log(|z|/|w|)} \}}{w}
\]
for some constant $c_2> 0$.

Finally we consider the interval $c_1 w \le |z| \le c_1' w$.
With $c = |z/w|$ we have
\begin{align*}
\overline f(z,w) &=  \int_0^1 
\left(  \Phi(xw) \exp\left (-i \frac{e^{-x^2w^2/2}}{\sqrt{2\pi}\, \Phi(xw)}xz \right) 
+  \Phi(-xw) \exp\left (i \frac{e^{-x^2w^2/2}}{\sqrt{2\pi}\, \Phi(-xw)}xz \right) \right)   \, dx \\
&= \frac 1w \int_0^{w} 
\left(  \Phi(v) \exp\left (-i \frac{e^{-v^2/2}}{\sqrt{2\pi}\, \Phi(v)}vc \right) 
+  \Phi(-v) \exp\left (i \frac{e^{-v2/2}}{\sqrt{2\pi}\, \Phi(-v)}vc \right) \right)  \, dv .
\end{align*}
By continuity it follows that uniformly for $c_1 \le c \le c_1'$ and $w\ge w_0$
\[
\left| \int_0^1 \Phi(v) \exp\left (-i \frac{e^{-v^2/2}}{\sqrt{2\pi}\, \Phi(v)}vc \right) 
\, dv \right| \le \int_0^1 \Phi(v)\, dv - \frac{c_2}2{}
\]
for some constant $c_2 > 0$. Hence
\[
|\overline f(z,w) | \le \frac 2w \int_0^{w}  \left( \Phi(v)  + \Phi(-v)\right)\, dv - \frac{c_2}{w} = 1 - \frac{c_2}{w},
\]
as proposed. (The case $w<0$ is completely the same.)
\end{proof}

\begin{lemma}\label{Le7.2-4p}
Suppose that $c_1> 0$ is a given constant. Then 
$\overline f(z,w)$ is given by,
\begin{equation}\label{eqLe7.2-4.1p}
\overline f(z,w) = 1 - \frac{k(z/w)}{w} + O\left( \frac zw e^{-w^2/2} \right)    
\end{equation}
uniformly for $|w|\ge 1$ and $|z|/|w| \ge c_1$, where the function $k(v)$ is given by
\[
k(v) = \int_{-\infty}^\infty \Phi(u)
\left( 1 - \exp\left( i \frac{e^{-u^2/2} u }{\sqrt{2\pi} \Phi(u)}  v    \right) \right) du
\]
that satisfies
\[
k(v) = \sqrt{2 \log(|v|)} + O(1) 
\]
and
\[
k'(v) =  \frac{c}{\sqrt{|v|}} \exp(i d v) +   O(|v|^{-1})
\]
as $|v|\to \infty$, $v\in \mathbb{R}$, where $c,d$ are non-zero constants and $d$ is real. Furthermore we have 
\[
\frac{\partial}{\partial z} \overline f(z,w)  = 
\frac{c'}{|w|^{3/2}\sqrt{|z|}} \exp(id z/w)
+O\left( \frac{1}{|zw|}\right)
\]
for some constant $c'$.
\end{lemma}

\begin{proof}
    Due to symmetry we have
    \begin{align*}
        \overline f(z,w) 
        &=  \int_0^1 \left( 
        \Phi(-xw) \exp\left( i \frac{e^{-x^2w^2/2}}{\sqrt{2\pi} \Phi(-xw)}  xz  \right)
         + \Phi(xw) \exp\left( -i \frac{e^{-x^2w^2/2}}{\sqrt{2\pi} \Phi(-xw)}  xz  \right) \right) dx \\
         &= 1 - \frac{1}{w} \int_0^{w}
      \Phi(-u) \left( 1-  \exp\left( i \frac{e^{-u^2/2}}{\sqrt{2\pi} \Phi(-u)}  u
         \frac zw \right)  \right) du \\
         & \qquad - \frac{1}{w} \int_0^{w} 
         \Phi(u) \left( 1-  \exp\left( -i \frac{e^{-u^2/2}}{\sqrt{2\pi} \Phi(u)}  u
         \frac zw \right)  \right)  du.
    \end{align*}
Furthermore we have
\[
    \int_{w}^\infty  \Phi(-u) \left| 1-  \exp\left( i \frac{e^{-u^2/2}}{\sqrt{2\pi} \Phi(-u)}  u
         \frac zw \right)  \right| du = 
         O\left( \int_{w}^\infty e^{-u^2/2}  \frac {du}u    \right)
         = O\left( e^{-w^2/2}  \right)
\]
and
\[
\int_{w}^\infty  \Phi(u) \left| 1-  \exp\left( -i \frac{e^{-u^2/2}}{\sqrt{2\pi} \Phi(u)}  u
         \frac zw \right)  \right| du = 
         O\left( \frac zw \int_{w}^\infty  e^{-u^2/2} u du  \right)
         = O\left( \frac zw e^{-w^2/2}  \right).
\]
Thus, (\ref{eqLe7.2-4.1p}) holds.

Next we observe that (for $v\ge 1$)
\begin{align*}
    &\int_{-\infty}^1 \Phi(u)
\left( 1 - \exp\left( i \frac{e^{-u^2/2}u}{\sqrt{2\pi} \Phi(u)}  v    \right) \right) du 
= \left( \int_{-\infty}^1 \Phi(u)  \right) = O(1), \\
&\int_{\sqrt{2\log v}}^\infty \Phi(u)
\left( 1 - \exp\left( i \frac{e^{-u^2/2}u}{\sqrt{2\pi} \Phi(u)}  v    \right) \right)
= O \left( v \int_{\sqrt{2 \log v}}^\infty e^{-u^2/2}u \, du  \right) = O(1).
\end{align*}
Thus, it remains to consider the integral
\begin{align*}
    &\int_{1}^{\sqrt{2\log v}} \Phi(u)
\left( 1 - \exp\left( i \frac{e^{-u^2/2}u}{\sqrt{2\pi} \Phi(u)}  v    \right) \right) du  \\
&= \sqrt{2 \log v} + O(1) - \int_{1}^{\sqrt{2\log v}} \Phi(u)
\exp\left( i \frac{e^{-u^2/2}u}{\sqrt{2\pi} \Phi(u)}  v    \right) du.
\end{align*}
For the last integral we observe that there is no stationary point 
(the only one appears for $u = u_0$, which satisfies $0< u_0 < 1$).
We have uniformly for $1\le u \le \sqrt{2\log v}$
\[
\left| \frac{\partial}{\partial u} \frac{e^{-u^2/2}u}{\sqrt{2\pi} \Phi(u)}  v  \right| \ge C_0 > 0
\]
for some constant $C_0> 0$. Hence, we can apply Lemma~\ref{Le5.2-2} to get the upper bound for the corresponding integral
\[
\int_1^{\sqrt{2\log v}} \Phi(u)
\exp\left( i \frac{e^{-u^2/2}}{\sqrt{2\pi} \Phi(u)}  v    \right) du = O(1).
\]
This shows that $k(v) = \sqrt{2\log v} + O(1)$ for $v\ge 1$. Then same arguments
apply for $v \le -1$.

Next, we have to deal with 
\[
k'(v) = \frac{-i}{\sqrt{2\pi}} \int_{-\infty}^\infty
\exp\left( i \frac{e^{-u^2/2}u}{\sqrt{2\pi} \Phi(u)}  v    \right) e^{-u^2/2}u\, du,
\]
where we again assume that $v\ge 1$. 
Since 
\[
\int_{\sqrt{2\log v}}^\infty e^{-u^2/2}u\, du = O\left( \frac{1}{v }\right)
\]
and by Lemma~\ref{Le5.2-2}
\[
\int_{-1}^1\exp\left( i \frac{e^{-u^2/2}u}{\sqrt{2\pi} \Phi(u)}  v    \right) e^{-u^2/2}u\, du 
= O\left( \frac 1v \right)
\]
it remains to consider the range $1\le |u| \le \sqrt{2\log v}$.

By another application of Lemma~\ref{Le5.2-2} it follows immediately that
\[
\int_{-\sqrt{2\log v}}^{u_0-\kappa} \exp\left( i \frac{e^{-u^2/2}}{\sqrt{2\pi} \Phi(u)}  v    \right) 
e^{-u^2/2}\, du = O\left( \frac 1v \right)
\]
Here we use the property that $\Phi(u) \sim e^{-u^2/2}/(|u| \sqrt{2\pi})$ as $u\to - \infty$
so that
\[
\left| \frac{\partial}{\partial u} \frac{e^{-u^2/2}u}{\sqrt{2\pi} \Phi(u)}  v     \right| 
\ge C_0 v
\]
for $-\sqrt{2\log v} \le u\le u_0-\kappa$
and some constant $C_0> 0$.

For the last integral we have a stationary phase at the unique zero $u_0$
of the function $\left(\frac{e^{-u^2/2}u}{\sqrt{2\pi} \Phi(u)} \right)'$.
The integral on the interval $[u_0-\kappa,u_0+\kappa]$ gives a contribution of the form
\[
 \frac{c}{\sqrt{|v|}} \exp(i d v) +   O(|v|^{-1})
\]
whereas the remaining integral on the interval $[u_0+\eta,\sqrt{2\log v}]$ can 
be again handled with
the help of Lemma~\ref{Le5.2-2} and provides another error term of 
order $O(|v|^{-1})$

Actually the representation 
for the derivative $\frac{\partial}{\partial z} \overline f(z,w) $
follows in the same way (we omit the details).
\end{proof}

\begin{lemma}\label{Le7.2-5}
   Suppose that $|z|\ge c_1 |w|$ for some $c_1> 0$. Then we have uniformly
    \[
    \frac{\partial}{\partial z} B(w,z) = 
    \frac{c''}{|w|^{7/2} \sqrt{|z|}} \exp(i d z/w) +  
    O \left( \frac{1}{w^3 z} \right).
    \]
    for some constant $c''$.
\end{lemma}

\begin{proof}
    By using the substitution $u = xw$ we obtain the representation
\[
 B(w,z) 
    =  {w^{-3}} \int_{-w}^{w} 
     \exp\left (-i \frac{e^{-u^2/2}}{\sqrt{2\pi}\,\Phi(u)} u \frac zw \right) 
     \left( \frac{e^{-u^2}}{2\pi \Phi(u)  }  + \frac{u e^{-u^2/2}}{\sqrt{2\pi}}  \right) u^2
    \, du
\]   
and consequently
\[
\frac{\partial B(w,z)}{\partial z}  
    =  \frac {-iw^{-4}}{1} \int_{-w}^{w} 
     \exp\left (-i \frac{e^{-u^2/2}}{\sqrt{2\pi}\,\Phi(u)} u \frac zw \right) 
     \left( \frac{ue^{-3u^2/2}}{(2\pi)^{3/2} \Phi(u)^2  }  + 
     \frac{u^2 e^{-u^2}}{{2\pi \Phi(u)}}  \right) u^2
    \, du
\]   
By Lemma~\ref{Le5.2-2} (and the property
$\Phi(u) \sim e^{-u^2/2}/(\sqrt{2\pi |u|})$ as $u\to - \infty$)  we obtain
(with the abbreviation $v = z/w$)
\[
\int_{-w}^{u_0-\kappa} 
     \exp\left (-i \frac{e^{-u^2/2}}{\sqrt{2\pi}\,\Phi(u)} u v \right) 
     \left( \frac{ue^{-3u^2/2}}{(2\pi)^{3/2} \Phi(u)^2  }  + 
     \frac{u^2 e^{-u^2}}{{2\pi \Phi(u)}}  \right) u^2 
    \, du = O \left( \frac 1v  \right).
\]
Finally, in the range $u_0-\eta \le u \le u_0+\eta$ we observe again a stationary 
point at $u_0$ which leads to the term
\[
\frac{c''}{\sqrt{|v|}} \exp(i d v) +  
    O \left( \frac{1}{v} \right).
\]
The remaining part $u_0+\eta \le u \le w$ of the integral is again of order $O(1/v)$
(by applying again Lemma~\ref{Le5.2-2} and proper upper bounds).
This completes the proof of the lemma.
\end{proof}

We recall the representation
$
{\mathbb{E}} S_\varepsilon(X^T)  = T\cdot J_0 + 2 \varepsilon \cdot J_1,
$
where
\small
$$
 J_1 = \frac {1} {2\pi} \int_{{\mathbb{R}}^2} 
 \overline f(w,{ z})^{T}
e^{-\varepsilon w^2 - 2 i\varepsilon  wz}
 \, dw   \, d{z},  \ \ \ 
J_0 = \frac {1} {2\pi} \int_{{\mathbb{R}}^2}  B(z,w)
 \overline f(w,{ z})^{T-1}
e^{-\varepsilon w^2 - 2 i\varepsilon  wz }
 \, dw   \, d{z}.
$$
\normalsize
The main challenge in the computation of the integrals $J_0$ and $J_1$ are the parts that
correspond to large $w$. %If $w$ is bounded then everything works out smoothly.
%\paragraph{Asymptotics of $J_1$.}
We the sake of brevity we concentrate on the integral $J_0$. The computations for $J_1$
are almost the same and are skipped.

\med
A: {\it The case $|w|\le 1$}.
If $|w|\le 1$ then we have the uniform bound $|\overline f(z,w)| \le C/|z|$   by Lemma~\ref{Le7.1-3}.
%So it is easy to handle the parts of the integral, where $z$ is large. 
We first look at the case, where
$|z|\le 2C$.
Here we certainly have the uniform representation (see Lemma~\ref{Le7.0-3})
\[
\overline f(z,w) = e^{-\frac{z^2}2 \overline B(w)} \left( 1 + O(z^3) \right)
\]
and by continuity
\[
|\overline f(z,w)| \le e^{-c_1 z^2}
\]
for some constant $c_1 > 0$.
If $|z| \ge 2 C$ then we have the trivial estimate $|\overline f(z,w)| \le C/|z|\le 1/2$ 
(see Lemma~\ref{Le7.1-3}).
Consequently, %the corresponding part of the integral $I$ is given by
\begin{align*}
J_{0,1} &= \frac {1}{2\pi} \int_{-\infty}^\infty \int_{-1}^{1}
 B(z,w) \overline f(w,{ z})^{T-1}
e^{-\varepsilon w^2 - 2 i\varepsilon  wz}
 \, dw   \, d{z} \\
 &= \frac {1} {2\pi} \int_{-1}^{1}  \int_{|z| \le T^{-1/3}} 
e^{-T \overline B(w) \frac{z^2}2 }
\left( 1 + O(z^2+Tz^3)\right) e^{-\varepsilon w^2 - 2 i\varepsilon  wz} \, dz \, dw \\
&+ \frac {1} {2\pi} \int_{-1}^{1}  \int_{T^{-1/3}\le |z|\le 2C} O\left( e^{-c_1 T z^2} 
\right) e^{-\varepsilon w^2} \, dz \, dw 
+ \frac {1} {2\pi} \int_{-1}^{1}  \int_{|z|\ge 2C} (C/|z|)^T e^{-\varepsilon w^2} 
\, dz \, dw \\
&= \int_{-1}^{1} \frac {\overline B(w)^{1/2}}{\sqrt{2\pi T }} 
e^{-2\varepsilon^2 w^2/(T \overline B(w))}  e^{-\varepsilon w^2} \, dw 
+ O\left( T^{-1} \right) + O\left( e^{- c_1 T^{1/3}} \right) + O(2^{-T}) \\
&= \frac 1{\sqrt{2\pi T}} \int_{-1}^{1}  \overline B(w)^{1/2}  e^{-\varepsilon w^2} \, dw
+ O\left(T^{-1}\right).
\end{align*}

\med
B: {\it The case $1\le |w|\le \eta T$ where $\eta = \eta(T) = c_6 (\log T)^{-3}\to 0$
and $c_6$ is sufficiently large}. 
We divide the integral over $z$  into several
parts.

The first part is the interval $|z| \le z_1 = |w|^{3/2} T^{-1/2} \eta^{-1/6}$, where
we use Lemma~\ref{Le7.0-3}
\begin{align*}
\overline f(z,w)^{T-1} &= e^{-T\overline B(w) \frac {z^2}2 + O(|z^2/w^3|+ T|z^3/w^4|) + O(T|z^4/w^6|) } \\
&= e^{-T\overline B(w) \frac {z^2}2 } \left( 1  + O(|z^2/w^3|+T|z^3/w^4|) + O(T|z^4/w^6|) \right).
\end{align*}
By using the substitution
$
v = z (T \overline B(w))^{1/2}   = \Theta \left( z T^{1/2} w^{-3/2} \right)
$
we have (with $v_1 = z_1 (T \overline B(w))^{1/2} = \Theta ( \eta^{-1/6} )$)
\begin{align*}
\int_{|z| \le z_1} e^{-T\overline B(w) \frac {z^2}2 - 2 i\varepsilon  wz} \, dz %\\
%&\qquad = \frac 1{\sqrt{T \overline B(w)}} \int_{|v| \le  v_1} e^{-\frac {v^2}2 - 2 i\varepsilon
 %wv/\sqrt{T\overline B(w)} }\, dv \\
= \frac {\sqrt{2\pi}}{\sqrt{T \overline B(w)}} e^{-2 \varepsilon^2 w^2/(T \overline B(w)) }
+ O\left( \frac{|w|^{3/2} \eta^{1/6}}{T^{1/2}} e^{-c \eta^{-1/3}}   \right)
\end{align*}
for some $c> 0$. Note that $c \eta^{-1/3} = c c_6 \log T$ so that 
$e^{-c \eta^{-1/3}} = T^{-cc_6}$ is an arbitrary large negative power in $T$ 
(when $c_6$ is sufficiently large).

Similarly we obtain
\begin{align*}
\int_{|z| \le z_1} e^{-T\overline B(w) \frac {z^2}2 } |z^2/w^3| \, dz  &=
O\left( \frac{|w|^{3/2}}{T^{3/2}} \right), \\
\int_{|z| \le z_1} e^{-T\overline B(w) \frac {z^2}2 } T|z^3/w^4| \, dz  &= 
O\left( \frac{|w|^{2}}T \right), \\
\int_{|z| \le z_1} e^{-T\overline B(w) \frac {z^2}2 } T|z^4/w^6| \, dz  &= O 
\left(  \frac{|w|^{3/2}}{T^{
3/2}} \right) .  
\end{align*}
Summing up we find
\begin{align*}
J_{0,21} &= \frac {1}{2\pi}  \int_{1\le |w|\le \eta T} \int_{|z|\le z_1}
 B(w,z) \overline f(w,{ z})^{T-1}
e^{-\varepsilon w^2 - 2 i\varepsilon  wz}
 \, dw   \, d{z} \\
&= \frac 1{\sqrt{2\pi T}} \int_{|w| \ge 1} \overline B(w)^{1/2} e^{-2 \varepsilon^2 
w^2/(T \overline B(w)) }
e^{-\varepsilon w^2} \,dw 
+ O\left( T^{-1/2}  \int_{\eta T}^\infty w^{-3/2} e^{-\varepsilon w^2} dw  \right)  \\
&+ O\left( T^{-3/2}  \int_1^{\eta T} w^{-3/2} e^{-\varepsilon w^2} dw  \right) 
+  O\left( T^{-1}  \int_1^{\eta T} w^{-1} e^{-\varepsilon w^2} dw  \right) \\
&=\frac 1{\sqrt{2\pi T}} \int_{|w| \ge 1} \overline B(w)^{1/2} e^{-2 \varepsilon^2 
w^2/(T \overline B(w)) }
e^{-\varepsilon w^2} \,dw 
+ O\left(  \frac{\log T}{T}  \right).
\end{align*}

Next suppose that $z_1 = |w|^{3/2} T^{-1/2} \eta^{-1/6} \le |z| \le c_1 |w|$, where $c_1$ 
sufficiently
small which ensures that (see Lemma~\ref{Le7.0-3})
\[
\overline B(w) \frac {z^2}2 \ge C \left( \frac{|z|^3}{|w|^4} + \frac{|z|^4}{|w|^6}  \right).
\]
Recall that $\overline B(w) = \Theta (|w|^{-3})$ for $|w|\ge 1$. Hence, 
there exists a constant $c > 0$ such that
$$
|\overline f (z,w)| \le e^{-c z^2/|w|^3}
$$
uniformly for $z_1\le |z| \le c_1 |w|$. This implies that the corresponding integral is
upper bounded by
\begin{align*}
J_{0,22} &= \frac {1}{2\pi}  \int_{1\le |w|\le \eta T} \int_{z_1\le |z|\le c_1 |w|}
 B(w,z) \overline f(w,{ z})^{T-1}
e^{-\varepsilon w^2 - 2 i\varepsilon  wz}
 \, dw   \, d{z} \\
 & = O\left( \frac{\eta^{1/6} e^{-c\eta^{-1/3}}}{T^{1/2}}   \int_{1\le w\le \eta T}  w^{-3/2}    
e^{-\varepsilon w^2 }\, dw \right)
 = O\left(  \frac{\eta^{1/6} e^{-c\eta^{-1/3}}}{ T^{1/2}} \right).
\end{align*}

Next suppose that $c_1|w| \le |z| \le c_1'|w|$ for an arbitrary constant $c_1' > 1$. 
By Lemma~\ref{Le7.2-3} we have the upper bound 
\[
|\overline f(z,w)| \le 1 - c_2/|w| \le e^{-c_2/|w|}
\]
and so we have (provided that $(T/\varepsilon)^{1/3} \le \eta T$
or equivalently $\varepsilon \ge c_6^3(\log T)^9/T^2$)
\begin{align*}
J_{0,23} &= \frac {1}{2\pi} \int_{1\le |w|\le \eta T} \int_{ c_1 |w| \le |z|\le c_1'|w|} 
  B(w,z)  \overline f(w,{ z})^{T-1}
e^{-\varepsilon w^2 - 2 i\varepsilon  wz}
 \, dz   \, d{w} \\
&= O\left( \int_{1\le w\le \eta T} w^{-2}  e^{-c_2 T/|w|- \varepsilon w^2}\, dw \right) \\
& = O\left( \int_{1\le w\le (T/\varepsilon)^{1/3}}  w^{-2} 
e^{-c_2 T/w}\, dw \right)
 + O\left( \int_{(T/\varepsilon)^{1/3} \le w \le \eta T} e^{-\frac{\varepsilon}2 w^2}\, dw \right) \\
& = O\left( e^{-c_2 T^{2/3}\varepsilon^{1/3}}  \right) = 
 O\left( \frac 1T \right)
\end{align*}
if $c_6$ is sufficiently large.

Finally suppose that $|z| \ge c_1 |w|$ (for some $c_1 > 1$). 
This range is split up into 
$c_1 |w|\le |z| \le e^{|w|^3}$ and 
$|z| \ge  e^{w^3}$. 

In the first case, that is $c_1 |w|\le |z| \le e^{|w|^3}$, 
we assume without loss of generality that $z> 0$ and $w> 0$.
We set (again)
\[
H(z) = B(w,z) \overline f(w,z)^{T-1},
\]
for which we certainly have
\[
\frac{1}{\eps w} \max_{w\le z \le e^{w^3}} |H(z)|
= O\left( \frac{e^{-cT/w}}{\eps w^4}  \right),
\]
and consider the derivative
\begin{align*}
    H'(z) &= B_z \overline f^{T-1} + B (T-1) \overline f^{T-2} \overline f_z \\
&= \frac{c''\overline f^{T-1}}{w^{7/2} \sqrt{z}} \exp\left(i d \frac zw\right) 
+ B(T-1) \overline f^{T-2} \frac{c'}{w^{3/2}\sqrt{z}} \exp\left( id \frac zw \right) \\
&+   O \left(  \frac{Te^{-cT/w}}{w^4 z}\right) =: H_1'(z) + H_2'(z) + H_e'(z),
\end{align*}
where $H_1'(z)$ and $H_2'(z)$ denote the two asymptotic leading terms
$H_e'(z)$ the error term. 

It is trivial to estimate the integral
\begin{align*}
\left|\int_{c_1w}^{e^{w^3}} H_e'(z) e^{-2i\eps wz}\, dz \right| 
&= O\left( \frac{T}w e^{-cT/w} \right).
\end{align*}
The other two corresponding integrals are more
delicate to study. Here we use a second partial
integration step:
\begin{align*}
   \left|\int_{c_1w}^{e^{w^3}} H_1'(z) e^{-2i\eps wz}\, dz \right| 
&=  \left|\int_{c_1w}^{e^{w^3}} 
\frac{c''\overline f^{T-1}}{w^{7/2} \sqrt{z}} 
e^{idz/w-2i\eps wz}\, dz \right| \\
& = O \left( \frac{e^{-cT/w}}{|2\eps w - d/w| \sqrt w}  
\right) \\
&+ O\left( \frac 1{|2\eps w - d/w| w^{7/2}} 
\int_{c_1w}^{e^{w^3}} \left| (\overline f^{T-1} z^{-1/2})_z  \right| dz
\right) \\
&= O\left( \left( \frac{T}{w^2} + \frac{1}{\sqrt w} \right) \frac{e^{-cT/w}}{|2\eps w - d/w| }    \right).
\end{align*}
Here we have used the upper bound
\[
 (\overline f^{T-1} z^{-1/2})_z = (T-1) \overline f^{T-2} z^{-1/2} - 
 \frac 12 \overline f^{T-1} z^{-3/2} 
 = O\left( \frac{T e^{-cT/w}}{w^{3/2} z} + \frac{e^{-cT/w}}{z^{3/2}}  \right)
\]
and the property that 
$
\int_{c_1w}^{e^{w^3}} \frac{dz}{z} = O(w^3).
$
Similarly we obtain
\[
  \left|\int_{c_1w}^{e^{w^3}} H_2'(z) e^{-2i\eps wz}\, dz \right|
  = O\left(   \frac{T^2 e^{-cT/w}}{|2\eps w - d/w|w^3} \right) 
\]
and consequently (by applying (\ref{eqintH}))
\begin{align*}
    &\int_{c_1w}^{e^{w^3}} B(w,z) \overline f(w,z)^{T-1} e^{-2i\eps wz} \, dz \\
&= O\left(  \frac{e^{-cT/w}}{\eps w^4} +\frac{T e^{-cT/w}}{\eps w^2}  
+  \left( \frac{T}{\eps w^3} + \frac{1}{\eps w^{3/2}} \right) \frac{e^{-cT/w}}{|2\eps w - d/w| }  + \frac{T^2 e^{-cT/w}}{\eps w^4 |2\eps w - d/w|}
\right).
\end{align*}
The only problem occurs in the third and fourth error term
if $w$ is close to $w_0 = \sqrt{d/(2\eps)}$ 
(that satisfies $2\eps w_0 - d/w_0=0$). Note that 
$|2\eps w - d/w| = \Omega(\eps|w-w_0|)$.

Since we have 
\begin{align*}
\int_1^{\eta T}  {e^{-cT/w - \varepsilon w^2}} \, {dw} 
 &= O\left( \int_1^{(T/\varepsilon)^{1/3}}  {e^{-c T^{2/3}\varepsilon^{1/3}}}  {dw} 
 + \int_{(T/\varepsilon)^{1/3}}^{\eta T}  e^{-\varepsilon w^2} \,dw  \right) \\
 &= O\left(  {e^{-(c/2) T^{2/3}\varepsilon^{1/3}}} \right) = O\left( \frac 1{T^K} \right)
\end{align*}
for any power $K>0$ as long as $\varepsilon =\Omega((\log T)^3 T^{-2} )$,
we will not face any problem for the first two error terms as well as for 
the third and fourth error term if we assume that $|w-w_0| \ge 1$.

So we finally consider the interval $[w_0-1,w_0+1]$ that we partition into three parts:
\[
[w_0-1,w_0+1] = [w_0-1, w_0-e^{-w_0^3}] \cup 
[w_0-e^{-w_0^3},w_0+e^{-w_0^3}] \cup [w_0+e^{-w_0^3}, w_0+1] = I_1 \cup I_2 \cup I_3.
\]
For the intervals $I_1$ and $I_3$ we have
\begin{align*}
    \int_{I_{1,3}} \frac{e^{-cT/w - \varepsilon w^2}}{|w-w_0|}\, dw 
    &= O\left( e^{-cT/(2w_0) - \varepsilon w_0^2}  \int_{I_{1,3}} \frac{dw}{|w-w_0|}  \right) \\
    &= O\left( e^{-cT/(2w_0) - \varepsilon w_0^2}  {w_0^3}  \right).
\end{align*}
Furthermore, in order to handle the interval $I_2$ we use the trivial upper bound
for the integral
\[
\int_{c_1w}^{e^{w^3}} B(w,z)  \overline f(w,{ z})^{T-1}\, dz  = O\left( e^{w_0^3} \frac{e^{-cT/w_0}}{w_0^3}    \right)
\]
which shows that the integral
\begin{align*}
    \int_{I_2} \int_{c_1 w}^{e^{w^3}} 
  B(w,z)  \overline f(w,{ z})^{T-1}
e^{-\varepsilon w^2 - 2 i\varepsilon  wz}
 \, dz   \, d{w} 
 &= O\left(  \frac{e^{-cT/w_0- \eps w_0^2}}{w_0^3}   \right) \\
 &= O\left(  {e^{-(c/2) T^{2/3}\varepsilon^{1/3}}} \right).
\end{align*}
Summing up, this shows that
\begin{align*}
 J_{0,24} &= \frac {1}{2\pi} \int_{1\le |w|\le \eta T} \int_{c_1 w}^{e^{w^3}} 
  B(w,z)  \overline f(w,{ z})^{T-1}
e^{-\varepsilon w^2 - 2 i\varepsilon  wz}
 \, dz   \, d{w}   \\
 &= O\left( \frac{T^2}{\eps^2} {e^{-(c/2) T^{2/3}\varepsilon^{1/3}}} \right) = O\left( \frac 1T \right)
\end{align*}
as long as $\varepsilon \ge c''(\log T)^3 T^{-2} $ for a proper constant $c'' > 0$.

In the second case, that is $z \ge e^{w^3}$  we get $|\overline f(z,w)| \le C_2 e^{w^2/2}/|z|$
and 
\[
\int_{e^{|w|^3}}^\infty \left| B(w,z) \overline f(w,z)^{T-1}   \right|\, dz
= O\left( \frac{|w|^{-3}}{T} e^{(T-1)w^2/2 - (T-2) |w|^3  }      \right)
= O\left( \frac 1T e^{-T |w|^3/2}  \right), 
\]
and consequently
\[
J_{0,25} = \frac {1}{2\pi} \int_{1\le |w|\le \eta T} \int_{ |z| \ge e^{|w|^3}} 
  B(w,z)  \overline f(w,{ z})^{T-1}
e^{-\varepsilon w^2 - 2 i\varepsilon  wz}
 \, dz   \, d{w} =  O\left( \frac 1T \right).
\]

\med

C: {\it The case $|w|\ge \eta T$}.
We partition the integration with respect to $z$ into three ranges:
$|z|\le c_1 |w|$, $c_1|w| \le |z| \le e^{|w|^3}$, and $|z|\ge e^{|w|^3}$.

In the first case we use the trivial estimate $B \overline f^{T-1} = O(w^{-3})$
and obtain
\begin{align*}
    J_{0,31} &=  \frac {1}{2\pi} \int_{|w|\ge \eta T} \int_{ |z|\le c_1 |w|} 
  B(w,z)  \overline f(w,{ z})^{T-1}
e^{-\varepsilon w^2 - 2 i\varepsilon  wz}
 \, dz   \, d{w} \\
&= O\left( \int_{\eta T}^\infty w^{-2} e^{-\varepsilon w^2} \, dw    \right) = O\left(  \frac{1}{\eta^3 T^3} e^{-\eps \eta^2 T^2}   \right) = 
O\left( e^{-c (\log T)^3}\right).
\end{align*}

For the second case we set $H(z) = B(w,z) \overline f(w,z)^{T-1}$ and 
derive in precisely the same way as in the last
part of Section~\ref{sec:keyestimates}
\[
\max_{c_1|w| \le z \le e^{|w|^3}} |H(z)| +
\left|\int_{c_1|w|}^{e^{|w|^3}} H'(z) e^{-2\eps wz}\, dz \right| = 
O\left( e^{-cT/|w|}  \right)
\]
for some $c> 0$. We recall that we apply a second partial integration,
the corresponding asymptotic representation for $B_z$ and $\overline f_z$
as well as the bound $|2\eps w - d/w| > \eps |w|$. 
This leads to 
\[
\int_{c_1|w|}^{e^{|w|^3}}  B(w,z) \overline f(w,z)^{T-1} e^{-2i\eps zw}\, dz
= O\left( \frac{1}{\eps |w|} e^{-cT/|w|}  \right).
\]
Thus, 
\begin{align*}
       J_{0,32} &=  \frac {1}{2\pi} \int_{|w|\ge \eta T} 
       \int_{  c_1 |w| \le |z|\le e^{|w|^3}} 
  B(w,z)  \overline f(w,{ z})^{T-1}
e^{-\varepsilon w^2 - 2 i\varepsilon  wz}
 \, dz   \, d{w} \\
&= O\left( \int_{\eta T}^\infty \frac{1}{\eps |w|} e^{-cT/|w|} 
e^{-\varepsilon w^2} \, dw \right) 
= O\left( \frac{1}{\eps \eta T} e^{-\eps \eta^2 T^2}  \right)
= O\left( e^{-c (\log T)^3}\right).
\end{align*}

Finally, for $|z|\ge e^{|w|^3}$ we use (as above) the upper bound
$|\overline f(w,z)| \le C_2 e^{w^2/2}/|z|$ and the resulting bound
\[
\int_{e^{|w|^3}}^\infty \left| B(w,z) \overline f(w,z)^{T-1}   \right|\, dz
= O\left( \frac 1T e^{-T |w|^3/2}  \right) 
\]
to obtain
\begin{align*}
 J_{0,33} &=  \frac {1}{2\pi} \int_{|w|\ge \eta T} \int_{ |z|\ge e^{|w|^3}} 
  B(w,z)  \overline f(w,{ z})^{T-1}
e^{-\varepsilon w^2 - 2 i\varepsilon  wz}
 \, dz   \, d{w} \\
&= O\left( \int_{\eta T}^\infty  \frac 1T  e^{-T|w|^3/2}
e^{-\varepsilon w^2} \, dw \right) 
= O\left( e^{-\eta^3 T^4/2}\right)
\end{align*}
which is certainly negligible. This completes the proof.
\medskip

\end{document}